\documentclass[10pt,twocolumn,letterpaper]{article}

\usepackage[pagenumbers]{cvpr} % To force page numbers, e.g. for an arXiv version

\usepackage{currfile} %< for \currfilebase macro

\usepackage{caption} %< for "\captionof" commands (teaser)
\definecolor{cvprblue}{rgb}{0.21,0.49,0.74}
\usepackage[pagebackref,breaklinks,colorlinks,allcolors=cvprblue]{hyperref}
\usepackage{multirow}
\usepackage{booktabs,graphicx,colortbl}

\def\confName{CVPR}
\def\confYear{2027}

\title{What Transfers to Action: Linking VLM Capabilities to VLA Performance}

\makeatletter
\newcommand{\authorfootnotestyle}{%
  \def\@makefnmark{\hbox{\@textsuperscript{\normalfont\@thefnmark}}}%
}
\makeatother

\author{\authorfootnotestyle
Pengyu Yan\textsuperscript{1}\thanks{Equal contribution.}\enspace
Yichen Zhu\textsuperscript{1}\footnotemark[1]\enspace
Kaixuan Wang\textsuperscript{2}\footnotemark[1]\thanks{Project leaders.}\enspace
Zecong Tang\textsuperscript{2}\footnotemark[1]\footnotemark[2]\\
Shaojia Xing\textsuperscript{3}\enspace
Yechi Liu\textsuperscript{4}\enspace
Haoran Li\textsuperscript{2}\enspace
Lingyi Meng\textsuperscript{1}\enspace
Songkai Cheng\textsuperscript{1}\\%
Tianjian Gao\textsuperscript{1}\enspace
Bolin Zhang\textsuperscript{1}\enspace%
Ping Luo\textsuperscript{2}\enspace
Yu Zhang\textsuperscript{1}\thanks{Corresponding author.}\\
\textsuperscript{1}Zhejiang University\enspace
\textsuperscript{2}The University of Hong Kong\\
\textsuperscript{3}Huazhong University of Science and Technology\\
\textsuperscript{4}Institute of Automation, Chinese Academy of Sciences
}
\begin{document}
\maketitle

\begin{abstract}
% Robotic manipulation requires generalization across diverse tasks, objects, and scenes.
%, yet robot demonstrations cannot cover every situation encountered in the open world. To solve the problem, 
% vision-language-action (VLA) models builds on vision-language models (VLMs) for the knowledge acquired from large-scale visual and language data during pretraining. 
Robotic manipulation requires generalization across diverse tasks, objects, and scenes.
To develop policies that generalize across these settings, researchers have sought to leverage world priors learned by vision-language models (VLMs) during pretraining, giving rise to the vision-language-action (VLA) paradigm.
This raises two questions:
% Does stronger performance by a VLM  correspond to better performance by the VLA built on that backbone? Can the VLM capabilities carry over through adaptation and influence the actions predicted by the resulting VLA?
Does stronger VLM performance correlate with better VLA performance? Do VLM capabilities persist through adaptation to influence action predictions?
To answer these questions, we introduce \textbf{VLM-VLA}, a systematic study framework that connects VLM capabilities to downstream VLA performance. It comprises \textbf{VLM-VLA-Bench}, a benchmark for manipulation-relevant VLM capabilities, and \textbf{VLM-VLA-Analysis}, which combines correlation and intervention analyses. 
We evaluate VLMs' manipulation-relevant capabilities using our benchmark and train VLA policies with these models as backbones. We find that higher VLM scores can correspond to higher closed-loop success rates, suggesting that benchmark performance can help predict downstream VLA performance.
To investigate the underlying mechanism, we use activation patching to show that counterfactual backbone features shift VLA action predictions toward their counterfactual counterparts. Moreover, a simple linear map from VLM channel locations associated with the selected capabilities partially predicts the locations of action-sensitive VLA channels.
Together, our findings link VLM capabilities to downstream VLA performance and suggest that these capabilities persist through adaptation to shape action predictions. The benchmark data and VLA checkpoints are available at \url{https://huggingface.co/VLM-VLA/VLM-VLA}.
\end{abstract}    
\section{Introduction}
\label{sec:introduction}

Robotic manipulation requires generalization across diverse tasks, objects, and scenes, as well as reliable behavior under disturbances and execution failures \citep{liberopro,robustvla}.
Yet robot demonstrations cannot cover every situation encountered in the open world. \citep{chi2023diffusion,spiridonov2025generalist}.
%
% To solve the problem, vision-language-action (VLA) models builds on vision-language models (VLMs) for the knowledge acquired from large-scale visual and language data during pretraining\citep{rt2,openvla,pi0,grootn1}.
%
To address this challenge, vision-language-action (VLA) models use vision-language models (VLMs) as backbones to draw on the knowledge these VLMs acquire during pretraining on large-scale visual and language data~\citep{rt2,openvla,pi0,grootn1}.
The knowledge provides priors to understand the world and language for VLA models, therefore allows them to handle those challenging tasks in robotic manipulation.

\begin{figure*}[t]
    \centering
    \includegraphics[width=\textwidth]{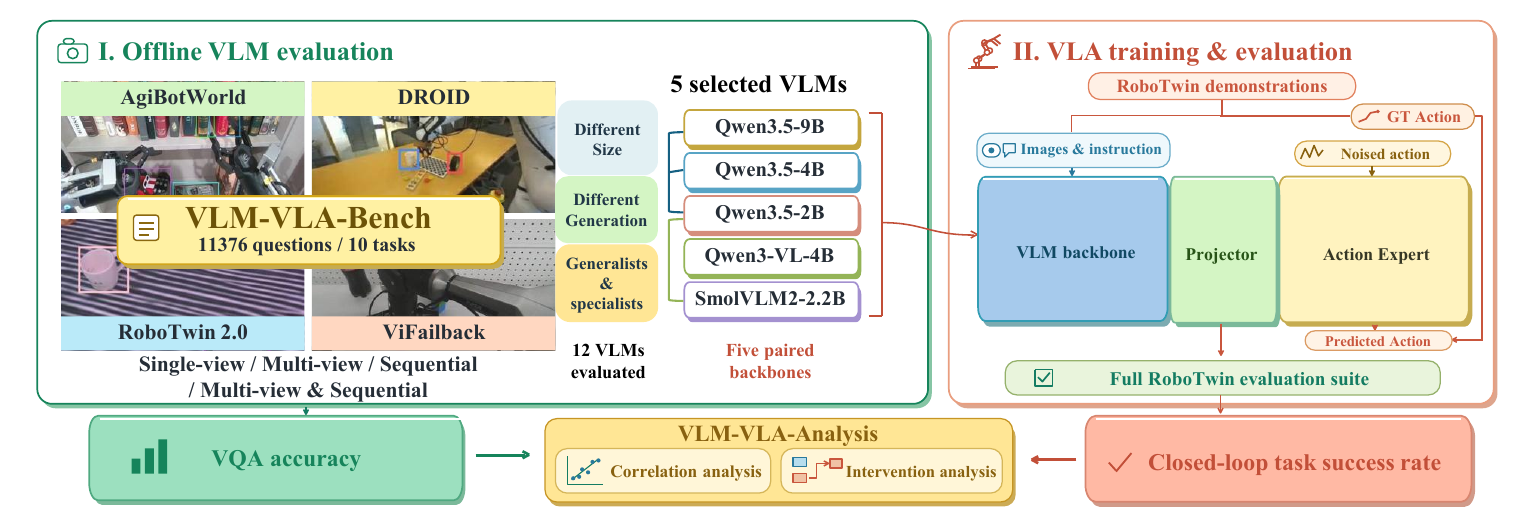}
    \caption{\textbf{Overview.}
    We evaluate 12 VLMs on VLM-VLA-Bench and adapt five matched backbones
    into VLA policies under the Starvla PI-v3 adaptation framework.
    Offline accuracy is compared with closed-loop success on the full
    RoboTwin evaluation suite.}
    \label{fig:method_overview}
\end{figure*}

However, broad VLM capabilities do not automatically translate into general and reliable robot control \citep{vlm4vla}, as pretrained capabilities may be preserved, weakened, or reshaped during VLA adaptation.  
Some studies evaluate VLMs through manipulation-relevant VQAs \citep{robo2vlm,mvrobobench,physbench} or as manipulation reasoners and agents \citep{manipbench,embodiedbench}, but do not reveal whether specific capabilities persist after VLA adaptation or affect downstream control.  
More direct studies compare the performance of different VLM backbones after VLA adaptation~\citep{robovlms,vlm4vla}, but do not propose a systematic way to assess VLM capabilities to better predict VLA performance, leaving open how their fine-grained capabilities and internal representations relate to downstream behavior.
These limitations raise two questions:
\textbf{Does stronger VLM performance correlate with better VLA performance?} and \textbf{Do VLM capabilities persist through adaptation to influence action predictions?}

To answer these questions, we introduce \textbf{VLM-VLA}, a framework that connects pretrained VLM capabilities to downstream VLA manipulation performance through a systematic study.
We first introduce a capability evaluation system built around \textbf{VLM-VLA-Bench}, which comprises 11376 multiple-choice questions drawn from both real-world and simulated robotic data sources.
To assess the capabilities VLMs are most likely to use in practical embodied manipulation settings, we design question-answering tasks in four areas: spatial understanding, semantic understanding, planning, and progress and failure assessment.
By distinguishing among visual input types, the benchmark further assesses how well VLMs use multi-view and temporal information, an ability that is particularly important for embodied manipulation.
We evaluate both general and embodied models on the selected tasks to characterize their capability boundaries.

We further propose \textbf{VLM-VLA-Analysis}, a paired framework that combines correlation and intervention analyses to relate VLM capabilities to downstream VLA performance.
We adapt five of the evaluated VLM backbones into VLA policies under a shared training recipe and evaluate each policy on the full RoboTwin suite~\citep{robotwin2}. Among the VLM backbones, both larger model size and newer model generation yield gains on the selected VQA tasks, which generally correspond to higher closed-loop manipulation success for VLAs built on those backbones.
%
% VQA accuracy on both multi-view and multi-view sequential tasks is positively associated with closed-loop success under the corresponding policy inputs. Although visual history improves policy success, the weaker linear association for multi-view sequential inputs suggests that current VLAs may not fully exploit their backbones' ability to use temporal information.
%
VQA accuracy correlates positively with closed-loop success under matched multi-view and multi-view sequential inputs. Visual history improves success, but the weaker linear correlation with history suggests that VLAs may underuse their backbones' temporal capabilities.
Our intervention analysis provides further evidence of how VLM capabilities relate to VLA action prediction. Replacing the output of a single projector with its counterfactual activation can shift the predicted action toward its counterfactual counterpart. Moreover, a simple linear map from the locations of VLM channels sensitive to questions probing the selected capabilities partially predicts which VLA channels are sensitive to the corresponding action change in the same scene.
Together, these findings suggest that the selected VLM capabilities contribute to downstream closed-loop manipulation and that some of the information encoded by their internal representations carries over through adaptation and helps shape VLA action predictions.

Our contributions are threefold:
\begin{itemize}
\item We introduce \textbf{VLM-VLA}, the first unified framework for evaluating VLM capabilities, analyzing their correlation with closed-loop VLA manipulation performance, and investigating the underlying mechanisms.
\item We develop \textbf{VLM-VLA-Bench}, a manipulation-centric benchmark spanning four capability categories, featuring multi-view and sequential QA, and integrating real-world and simulated scenarios.
\item We conduct \textbf{VLM-VLA-Analysis} and find a strong correlation between VLM capabilities and VLA success rates. We further provide empirical evidence for a mechanism underlying this link through intervention analysis.
\end{itemize}

\section{Related Works}
%
% Requires booktabs, graphicx, amssymb, and xcolor.
\begin{table*}[!htbp]
\centering
\caption{Comparison of embodied VLM benchmarks and VLM--VLA studies.
SR denotes downstream success rate. Correlation analysis relates VLM scores to VLA SR. VLA training by input type distinguishes between training VLA policies with current frames alone and training them with additional historical frames.}
\label{tab:related-work-comparison}
\newcommand{\RWYes}{\textcolor[RGB]{25,113,65}{\ensuremath{\checkmark}}}
\newcommand{\RWNo}{\textcolor[RGB]{166,52,52}{\ensuremath{\times}}}
\footnotesize
\setlength{\tabcolsep}{3pt}
\renewcommand{\arraystretch}{0.94}
\newcommand{\RelatedWorksBody}{%
\begin{tabular}{@{}lcccccccc@{}}
\toprule
&
\multicolumn{3}{c}{VLM assessment} &
\multicolumn{3}{c}{Action and control} &
\multicolumn{2}{c}{Capability--control link} \\
\cmidrule(lr){2-4}
\cmidrule(lr){5-7}
\cmidrule(l){8-9}
Work &
\shortstack{Skill\\evaluation} &
\shortstack{Input-type\\breakdown} &
\shortstack{Simulated\\and real-world data} &
\shortstack{Closed-loop\\VLA evaluation} &
\shortstack{Multiple\\backbones} &
\shortstack{VLA training by\\{input type}} &
\shortstack{Correlation\\analysis} &
\shortstack{Mechanisms of\\capability transfer} \\
\midrule
\multicolumn{9}{@{}l}{\textit{Embodied VLM benchmarks}} \\
PhysBench \citep{physbench}
  & \RWYes & \RWNo & \RWYes & \RWNo & \RWNo & \RWNo & \RWNo & \RWNo \\
EmbodiedBench \citep{embodiedbench}
  & \RWYes & \RWNo & \RWNo & \RWNo & \RWNo & \RWNo & \RWNo & \RWNo \\
Robo2VLM \citep{robo2vlm}
  & \RWYes & \RWNo & \RWNo & \RWNo & \RWNo & \RWNo & \RWNo & \RWNo \\
MV-RoboBench \citep{mvrobobench}
  & \RWYes & \RWNo & \RWNo & \RWNo & \RWNo & \RWNo & \RWNo & \RWNo \\
RoboBench \citep{robobench}
  & \RWYes & \RWNo & \RWNo & \RWYes & \RWNo & \RWNo & \RWYes & \RWNo \\
RoboProcessBench \citep{roboprocessbench}
  & \RWYes & \RWNo & \RWNo & \RWNo & \RWNo & \RWNo & \RWNo & \RWNo \\
ManipBench \citep{manipbench}
  & \RWYes & \RWNo & \RWYes & \RWNo & \RWNo & \RWNo & \RWNo & \RWNo \\
\midrule
\multicolumn{9}{@{}l}{\textit{VLM--VLA studies}} \\
RoboVLMs \citep{robovlms}
  & \RWNo & \RWNo & \RWNo & \RWYes & \RWYes & \RWNo & \RWNo & \RWNo \\
VLM4VLA \citep{vlm4vla}
  & \RWNo & \RWNo & \RWNo & \RWYes & \RWYes & \RWNo & \RWYes & \RWNo \\
VLANeXt \citep{vlanext}
  & \RWNo & \RWNo & \RWNo & \RWYes & \RWYes & \RWNo & \RWNo & \RWNo \\
VLA-Adapter \citep{vlaadapter}
  & \RWNo & \RWNo & \RWNo & \RWYes & \RWYes & \RWNo & \RWNo & \RWNo \\
ERIQ / GenieReasoner \citep{eriq}
  & \RWYes & \RWNo & \RWNo & \RWYes & \RWNo & \RWNo & \RWYes & \RWNo \\
CometVLA \citep{cometvla}
  & \RWYes & \RWNo & \RWYes & \RWYes & \RWNo & \RWNo & \RWYes & \RWNo \\
Activation steering~\citep{haon2025mechanistic}
  & \RWNo & \RWNo & \RWNo & \RWYes & \RWYes & \RWNo & \RWNo & \RWNo \\
VLA-Trace~\citep{shi2026vlatrace}
  & \RWNo & \RWNo & \RWNo & \RWYes & \RWYes & \RWNo & \RWNo & \RWNo \\
Act2Answer~\citep{kachaev2026doesvlaknowbasics}
  & \RWYes & \RWNo & \RWNo & \RWYes & \RWYes & \RWNo & \RWNo & \RWYes \\
\midrule
\textbf{VLM-VLA (ours)}
  & \RWYes & \RWYes & \RWYes & \RWYes & \RWYes & \RWYes & \RWYes & \RWYes \\
\bottomrule
\end{tabular}%
}
\resizebox{\textwidth}{!}{\RelatedWorksBody}
\end{table*}

\textbf{Vision-language-action models.}  
VLA models map visual observations and language instructions to robot actions, with early systems showing that large-scale vision-language pretraining and multi-task demonstrations can improve generalization beyond narrowly trained manipulation skills \citep{brohan2022rt,rt2,openvla}.  
With growing model and data scale, generalist VLAs have expanded to broader tasks, scenes, and robot embodiments through increasingly diverse robot datasets and pretrained backbones \citep{openxembodiment2023,team2024octo,openvla,pi0,grootn1}.  
Recent systems further target open-world and long-horizon manipulation through richer task reasoning, semantic subgoals, visual context, and hierarchical decision making \citep{pi05,geminirobotics,shi2025hi,lin2025onetwovla,zhang2026pelican,zhang2026pelicanunify10unifiedembodied}.  
Despite this progress, current VLAs remain vulnerable to task, environment, and execution shifts, with substantial performance degradation under distribution changes and perturbations \citep{liberopro,robustvla}. To address these limitations, ongoing research focuses on improving the generalization and robustness of VLA models across unseen tasks, environments, and execution conditions.

\textbf{Embodied perception and reasoning.}
To assess the visual and reasoning capabilities that robot policies may draw on, early VLM benchmarks for embodied tasks focused primarily on spatial perception~\citep{du-etal-2024-embspatial}.
Subsequent work extended these evaluations to embodied decision-making in robotic manipulation scenarios~\citep{embodiedbench,robobench}.
Evaluations built from robot demonstrations, multi-view observations, and execution traces further cover a broad range of manipulation-related capabilities, but correctly answering manipulation questions does not necessarily imply effective closed-loop control\citep{robo2vlm,mvrobobench,robobench,roboprocessbench}.
ManipBench~\citep{manipbench} compares VLM reasoning scores with real-robot task success when the models select among candidate actions, but using a VLM to select actions differs from training it as the backbone of a VLA policy.
Existing evaluations have not systematically examined how the correlation between measured VLM capabilities and downstream VLA manipulation performance varies different settings

\textbf{Transferring VLM capabilities to VLA control.}
To study how VLM capabilities relate to VLA control, comparative studies examine how policy performance varies with the different backbone and the architecture used for action prediction~\citep{robovlms,vlm4vla,vlanext,vlaadapter}.
Mechanistic studies examine VLA representations to probe what information survives adaptation and which features influence predicted actions~\citep{kachaev2026doesvlaknowbasics,shi2026vlatrace,haon2025mechanistic,grant2026features}.
With these questions in view, adaptation methods explore how to preserve pretrained capabilities during action learning or strengthen embodied capabilities through joint training on reasoning and action~\citep{eriq,cometvla,driess2025knowledgeinsulating,hancock2025actionsaslanguage}.
However, direct evidence linking pretrained VLM capabilities to VLA performance remains limited.
Few comparative studies assess manipulation-relevant VLM capabilities or examine whether they influence VLA actions. Mechanistic studies have identified action-influencing features, yet their links to specific VLM capabilities remain unclear. These gaps motivate a unified framework to evaluate VLM capabilities, relate them to VLA performance, and investigate the underlying mechanisms.
% Few comparative studies assess the specific capabilities that robot policies draw on during manipulation, leaving open whether those capabilities evaluated by their methods influence VLA actions.
%
% Mechanistic studies have identified features that influence VLA actions and found that VLAs retain some information from their pretrained backbones. How these features or this retained information relate to specific capabilities of the original VLM remains unclear.
%
% These findings point to the need for a systematic approach that combines VLM capability assessment with evaluation of VLA control performance and examines the mechanisms linking the two.
%

\section{VLM-VLA}
% VLM-VLA

We introduce \textbf{VLM-VLA}, a unified framework for studying how pretrained VLM capabilities relate to and transfer into downstream VLA manipulation.  
It consists of \textbf{VLM-VLA-Bench} for capability evaluation and \textbf{VLM-VLA-Analysis} for linking these capabilities to downstream behavior through correlation and intervention analyses.  

\begin{figure*}[t]
    \centering
    \includegraphics[width=\textwidth]{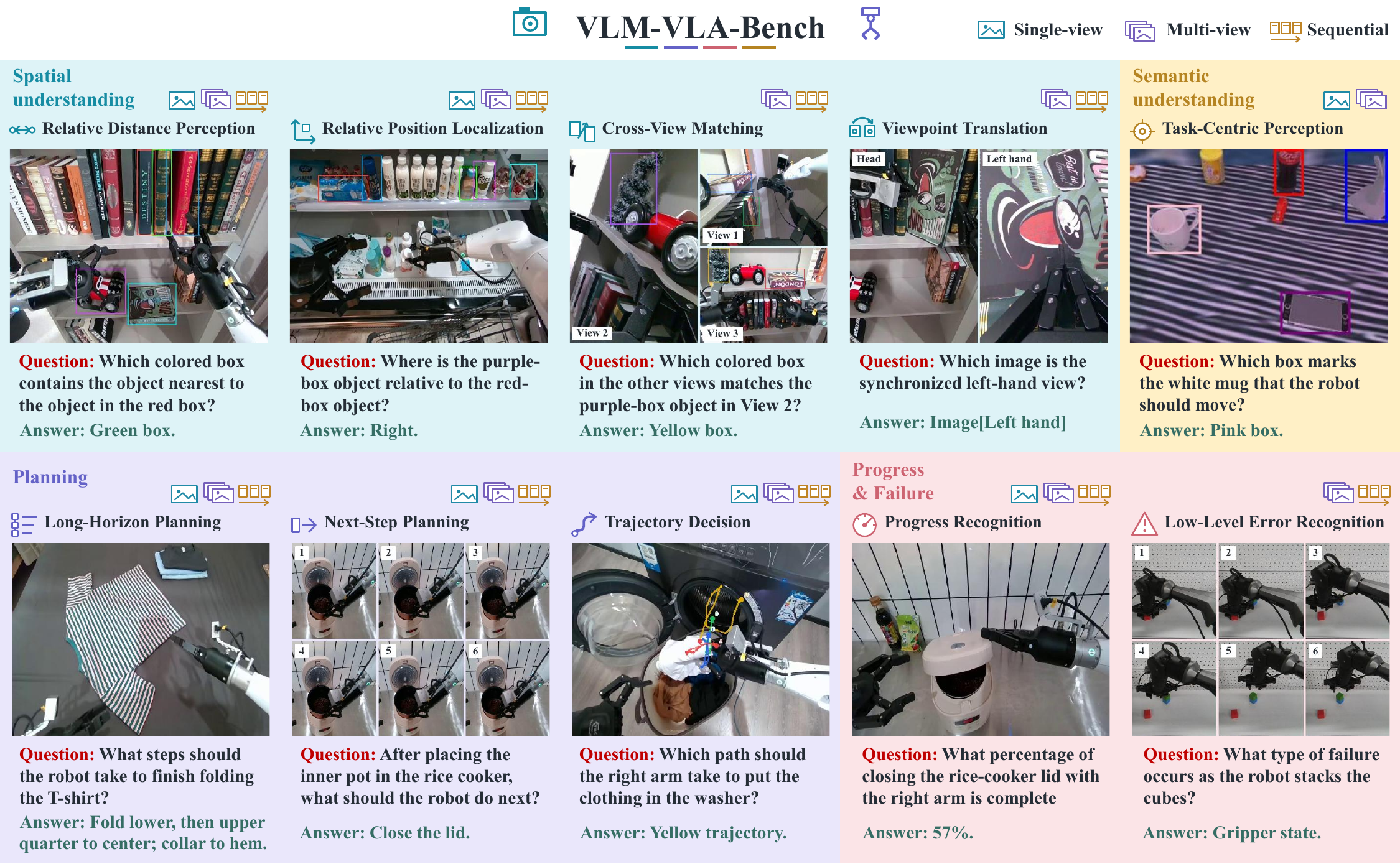}
    \caption{Representative examples from VLM-VLA-Bench.
    Background colors distinguish four task categories:
    spatial understanding, semantic understanding, planning,
    and progress and failure.
    Icons indicate the input types supported by each task.
    For clarity, only simplified versions with ground-truth answers
    are presented here, omitting distractors.}
    \label{fig:benchmark_examples}
\end{figure*}

\subsection{VLM-VLA-Bench}

\subsubsection{Preliminaries}

To study the relationship between VLM capabilities and VLA control performance in manipulation settings, we need to design evaluation tasks that target the VLM capabilities more likely to be used in practice during embodied manipulation.
Based on the information required for manipulation, we therefore select tasks covering understanding spatial relations, identifying the target specified by an instruction, determining what to do next, and assessing execution progress and failures.
In addition to what is being reasoned about in each task, how visual evidence is structured across space and time also directly affects policy performance in embodied manipulation. Specifically, models must integrate cues across viewpoints, track changes over time, and jointly leverage spatio-temporal context. To characterize these dimensions separately, we organize the visual inputs into four settings: single-view, multi-view, sequential, and multi-view sequential.

\textit{Spatial understanding} examines how models interpret the spatial structure of the scene.
It includes Cross-View Matching (CVM), Relative Distance Perception (RDP), Relative Position Localization (RPL), and Viewpoint Translation (VT), covering object correspondence, spatial relations, and viewpoint changes.
These tasks assess whether models can extract consistent spatial information from observations and change spatial relations through their own actions to reach a target state during manipulation.

\textit{Semantic understanding} is assessed through Task-Centric Perception (TCP), which identifies the manipulation target relevant to an instruction.
This capability connects language understanding with scene perception, testing whether a model can distinguish task-relevant objects from distractors and determine what the robot should manipulate.

\textit{Planning} connects scene understanding to subsequent behavior: Next-Step Planning (NSP) selects the immediate next operation, Long-Horizon Planning (LHP) identifies the remaining ordered steps, and Trajectory Decision (TD) selects an end-effector motion.
These tasks cover decisions across temporal scales and action granularities, testing whether models can infer subsequent behavior from high-level operation sequences to local motion selection.

\textit{Progress and failure} includes Progress Recognition (PR), which requires locating the current observation within an ongoing manipulation step, and Low-Level Error Recognition (LER), which distinguishes the low-level cause of an observable failure.
These capabilities characterize a model's understanding of execution state and are relevant to determining whether an action should continue, an operation has been completed, or execution has deviated from the intended outcome.
Figure~\ref{fig:benchmark_examples} provides representative examples across the four capability categories and visual input settings.

\subsubsection{Benchmark Construction}
% VLM-VLA-Bench

We construct VLM-VLA-Bench through a pipeline of robotic observation sampling, VQA construction, and human-in-the-loop quality review, as detailed below.

\textbf{Data sources and observation sampling.}
We draw from four robotic data sources: AgiBotWorld \citep{agibotworld}, DROID \citep{droid}, RoboTwin 2.0 \citep{robotwin2}, and ViFailback \citep{vifailback}.
These sources provide multi-scene and multi-task complementary observations of real and simulated manipulation.
We sample individual frames, synchronized camera groups, temporal sequences, and multi-view sequences while preserving their correspondence with the execution records. 

\textbf{VQA construction.}
We construct multiple-choice questions grounded in robotic observations and their annotations, drawing on object information, camera geometry, and temporal and execution records.
VLMs assist in proposing candidate content and checking its correspondence with the observations and instructions, while grounding and segmentation models support object localization \citep{groundingdino,sam,sam2}.
Each question is paired with observations that provide the evidence needed for the intended judgment.
To make the answer challenging but without ambiguity, we construct plausible distractors from scene objects, adjacent episodes, alternative views or motions, and modified action sequences.
The resulting questions are collected into a shared VQA pool for subsequent quality review.
Figure~\ref{fig:benchmark_construction_appendix} illustrates how we construct questions for each benchmark task.

\begin{figure}[t]
  \centering
    \vspace{0pt}
    \includegraphics[width=\linewidth]{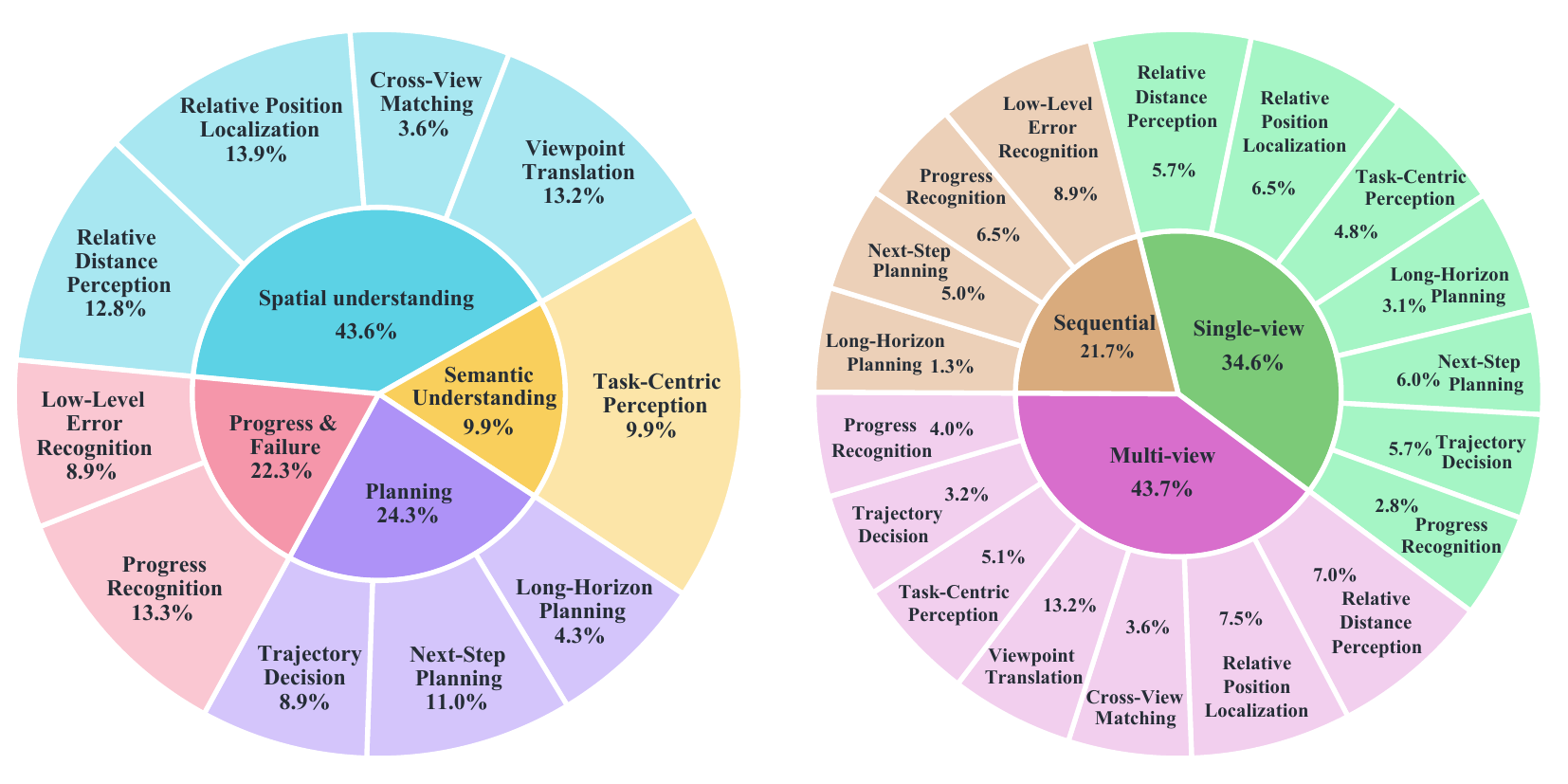}
    \caption{Task and input distributions across the single-view, multi-view, and sequential subsets of VLM-VLA-Bench. Sector sizes are adjusted for readability.}
    \label{fig:benchmark_distributions}
\end{figure}

\textbf{Human-in-the-loop quality review.}
We adopt a three-stage human-in-the-loop quality control process comprising automated checks, VLM-assisted semantic screening, and human review.
First, sharpness, exposure, and contrast checks, together with DINOv2 feature similarity \citep{dinov2}, remove visually degraded and near-duplicate candidates.
VLMs then assess whether candidates are suitable for the intended task under their input setting.
Human reviewers further filter these candidates, resolving ambiguous and unclear samples.

\textbf{Statistics.}
After quality review, VLM-VLA-Bench contains 11,376 evaluation examples across ten manipulation-related tasks and four input settings: 2,639 single-view, 3,335 multi-view, 1,658 sequential, and 3,744 multi-view sequential examples.
Figure~\ref{fig:benchmark_distributions} summarizes the distribution across task categories and input settings.

\subsection{VLM-VLA-Analysis}

\subsubsection{Correlation Analysis}

We use correlation analysis to show how the selected VLM capabilities relate to VLA performance.
From the evaluated VLMs, we select five to compare models of different sizes within the same generation and models of the same size across generations.
To examine how the ability to integrate information across views and over time relates to VLA performance, we train two policies per backbone, one with multi-view inputs and one with multi-view sequential inputs.
For each policy input setting, we correlate closed-loop success rates across backbones with VQA accuracy on the matching input subset and on the full benchmark. We use the correlation with single-view VQA accuracy as a reference.
We use Pearson's $r$ to measure linear association and Spearman's $\rho$ to measure rank agreement. We compute a two-sided exact $p$-value for $\rho$ by permuting policy success rates across backbones.

\begin{table*}[t]
  \centering
  \caption{Accuracy (\%) of 12 VLMs on VLM-VLA-Bench. Each task pools its available input settings by sample count. Overall accuracy pools all 11,376 examples. Bold and underlining mark the \textbf{highest} and \underline{second-highest} accuracies in each column, respectively.}
  %
  % RDP: Relative Distance Perception; RPL: Relative Position Localization; CVM: Cross-View Matching; VT: Viewpoint Translation; TCP: Task-Centric Perception; TD: Trajectory Decision; NSP: Next-Step Planning; LHP: Long-Horizon Planning; PR: Progress Recognition; LER: Low-Level Error Recognition.
  \label{tab:v2-vlm-task-input}

  \footnotesize
\setlength{\tabcolsep}{5pt}
\renewcommand{\arraystretch}{0.94}
\newcommand{\VLMAccuracyBody}{%
  \begin{tabular}{l*{11}{c}}
    \toprule
    & \multicolumn{4}{c}{Spatial understanding} & \multicolumn{1}{c}{\shortstack{Semantic\\understanding}} & \multicolumn{3}{c}{Planning} & \multicolumn{2}{c}{\shortstack{Progress\\and failure}} & \\
    \cmidrule(lr){2-5}\cmidrule(lr){6-6}\cmidrule(lr){7-9}\cmidrule(lr){10-11}
    Model & RDP & RPL & CVM & VT & TCP & TD & NSP & LHP & PR & LER & Overall \\
    \midrule
    
    \rowcolor[gray]{0.95}
    \multicolumn{12}{c}{\textbf{General VLMs}} \\
    \midrule
    Qwen3.5-9B & \textbf{71.03} & \textbf{33.29} & \underline{80.79} & 20.43 & \textbf{89.83} & \textbf{45.90} & \underline{38.15} & \textbf{78.47} & 30.97 & \underline{39.09} & \textbf{44.64} \\
    Qwen3.5-4B & \underline{64.25} & \underline{32.59} & 73.58 & 22.03 & \underline{87.85} & \underline{45.56} & \textbf{40.59} & \underline{74.64} & \textbf{31.91} & 36.88 & \underline{43.58} \\
    Qwen3.5-2B & 39.29 & 22.35 & 74.67 & 23.73 & 80.05 & 38.84 & 33.28 & 42.58 & \underline{31.32} & 33.95 & 36.35 \\
    Qwen3-VL-4B & 24.35 & 18.66 & 35.59 & \underline{25.97} & 50.86 & 28.59 & 35.38 & 65.07 & 25.81 & \textbf{40.19} & 31.21 \\
    InternVL3-2B & 24.19 & 22.08 & \textbf{87.99} & \textbf{26.51} & 31.57 & 30.30 & 26.81 & 44.50 & 27.16 & 33.95 & 30.47 \\
    Qwen2.5-VL-3B & 25.19 & 16.78 & 37.77 & 25.39 & 47.69 & 34.97 & 28.07 & 50.24 & 22.93 & 30.42 & 28.43 \\
    PaliGemma-3B & 26.12 & 16.09 & 37.55 & 24.69 & 40.95 & 29.50 & 23.78 & 27.75 & 26.22 & 18.81 & 25.28 \\
    SmolVLM2-2.2B & 24.42 & 10.65 & 31.22 & 25.07 & 26.16 & 23.58 & 26.55 & 28.23 & 29.56 & 28.29 & 24.71 \\
    \midrule
    
    \rowcolor[gray]{0.95}
    \multicolumn{12}{c}{\textbf{Embodied VLMs}} \\
    \midrule
    HY-Embodied-0.5 & 35.44 & 21.45 & 38.43 & 23.31 & 71.99 & 32.35 & 32.86 & 40.91 & 30.73 & 25.79 & 32.06 \\
    RoboBrain2.0-7B & 29.12 & 14.90 & 42.36 & 25.23 & 43.86 & 31.89 & 28.99 & 64.35 & 25.75 & 33.95 & 29.76 \\
    Embodied-R1-3B & 26.96 & 16.99 & 48.47 & 24.16 & 37.78 & 31.78 & 27.23 & 58.13 & 20.35 & 28.73 & 27.59 \\
    Cosmos-Reason1-7B & 26.96 & 12.81 & 35.37 & 25.81 & 28.40 & 31.78 & 32.27 & 54.07 & 30.62 & 33.95 & 28.73 \\
    \bottomrule
  \end{tabular}%
  }
\sbox{0}{\VLMAccuracyBody}
\addtolength{\tabcolsep}{\dimexpr\wd0/90\relax}
\resizebox{\textwidth}{!}{\VLMAccuracyBody}
\end{table*}

\subsubsection{Intervention Analysis}
\label{sec:intervention_analysis}

The correlation analysis examines the statistical association between the selected VLM capabilities in embodied settings and the manipulation performance of the corresponding VLAs.
To provide further empirical evidence on whether the selected capabilities transfer to VLA manipulation, we construct two types of factual--counterfactual pairs:
\begin{itemize}
\item \textbf{Visual position swap (Q1).} We keep the instruction fixed and swap the horizontal positions of two objects.
\item \textbf{Instruction role swap (Q2).} We keep the images fixed and swap the roles of the manipulated object and the reference object in the instruction.
\end{itemize}
Using these pairs, we conduct two complementary analyses to examine whether the selected VLM capabilities transfer through adaptation and thereby influence the VLA's action predictions.

\textbf{Single-projector activation patching.}
To test how a counterfactual change affects action prediction, we intervene at the interface between the VLM backbone and the action expert. For each Q1 or Q2 pair, let $r$ denote the recipient condition, $d$ the opposite (donor) condition, and $C_k^r$ the complete output tensor of projector $k$ under $r$. We patch one projector $j$ used by the action expert at a time:
\begin{equation}
  \widetilde C_k^{(j)} =
  \begin{cases}
    C_k^d, & k=j,\\
    C_k^r, & k\ne j .
  \end{cases}
\end{equation}
We repeat the intervention in both directions for each $j\in\{0,2,\ldots,30\}$, keeping the recipient inputs and inference noise fixed.

Let $a_r$ and $a_d$ be the unedited action chunks in normalized action space and $\tilde a_r^{(j)}$ the recipient prediction after patching projector $j$. We measure how far the prediction shifts along the action difference between the conditions:
\begin{equation}
  q_j = \frac{\langle \tilde a_r^{(j)}-a_r,\,a_d-a_r\rangle}
                    {\|a_d-a_r\|_2^2}.
\end{equation}
We average $q_j$ over both directions within each pair and report the fraction of pairs with $q_j>0$ in both directions. This fraction measures how consistently the intervention shifts the predicted action in the donor direction.

\textbf{Channel localization and representational alignment.}
\label{sec:channel_localization}
We separately rank MLP channels in the pretrained VLM and the fine-tuned VLA by their sensitivity to the same counterfactual change. For the VLM, the readout $f$ is the donor-answer logit minus the recipient-answer logit. For the VLA, $f$ is the projection of the predicted action change onto the donor direction, normalized as in $q$. For channel $j$ at layer $\ell$, we estimate the directional effect of replacing its activation $h^r$ with $h^d$:
\begin{equation}
  s_{\ell j}^{r\leftarrow d}
  = \frac{1}{|T|}\sum_{t\in T}
    (h^d_{\ell t j}-h^r_{\ell t j})
    \frac{\partial f}{\partial h^r_{\ell t j}} .
\end{equation}
We use the weaker of the two directional scores within each pair and select high-scoring channels in a discovery scene. This yields a VQA-sensitive set $S_Q$ and an action-sensitive set $S_A$.

For each scene pair $i$, we encode $S_{Q,i}$ and $S_{A,i}$ as binary vectors $x_i$ and $y_i$, respectively, indexed by layer and channel. For Q1 and Q2 separately, we fit a simple ridge regression with intercept $b$ on 120 training pairs to predict $y_i$ from $x_i$:
\begin{equation}
  (\widehat W,\widehat b)=\arg\min_{W,b}
  \sum_{i=1}^{120}\|y_i-Wx_i-b\|_2^2+\lambda\|W\|_F^2 .
\end{equation}
For each held-out pair, we use its VLM vector $x_i$ to predict VLA channel scores $\widehat y_i=\widehat W x_i+\widehat b$. The $K$ highest-scoring channels form the predicted set $\widehat S_{A,i}$. We measure its overlap with the observed set $S_{A,i}$ as $|\widehat S_{A,i}\cap S_{A,i}|/K$. As a baseline, we predict the same $K$ VLA channels for every held-out pair, selecting those that occur most frequently in the training sets $S_{A,i}$.

\section{Experiments}
\subsection{Experimental Setup}
\label{sec:experimental_setup}

\textbf{VLM evaluation.}
We evaluate 12 VLMs, including Qwen3.5-2B/4B/9B~\citep{qwenteam2026qwen35omnitechnicalreport}, Qwen3-VL-4B~\cite{bai2025qwen3vltechnicalreport}, InternVL3-2B~\citep{zhu2025internvl3exploringadvancedtraining}, Qwen2.5-VL-3B~\citep{bai2025qwen25vltechnicalreport}, PaliGemma-3B~\citep{beyer2024paligemmaversatile3bvlm}, SmolVLM2-2.2B~\citep{marafioti2025smolvlmredefiningsmallefficient}, HY-Embodied-0.5~\citep{x2026hyembodied05embodiedfoundationmodels}, RoboBrain2.0-7B~\citep{robobrain2}, Embodied-R1-3B~\citep{yuan2026embodiedr1reinforcedembodiedreasoning}, Cosmos-Reason1-7B~\citep{nvidia2025cosmosreason1physicalcommonsense}. The setting covers mainstream open-source
backbones used in VLA models and models specifically
trained for embodied understanding and reasoning.
We use each model's native processor and require answers
in a constrained JSON format.
For models with a single-image
interface, multiple observations are combined into a
labeled image grid.
We report overall accuracy, computed
as the fraction of correctly answered questions, alongside
results broken down by task and input type.

\textbf{VLA training and evaluation.}
We select five backbones for paired VLM--VLA evaluation:
Qwen3.5-2B, Qwen3.5-4B, Qwen3.5-9B,
Qwen3-VL-4B-Instruct, and SmolVLM2-2.2B.
We adopt the PI-v3 architecture provided by
StarVLA \citep{starvla}, a modified version of
$\pi_0$ \citep{pi0}, and adapt its input processing
and representation interfaces to accommodate each backbone.
Additional training settings are provided in the appendix.
We evaluate the final checkpoints on the full RoboTwin
evaluation suite \citep{robotwin2} following its official
evaluation protocol, and report per-task success rates
and the mean success rate across all 50 tasks.

\textbf{Intervention analysis.}
We construct factual--counterfactual pairs and use 16 pairs per setting (Q1 and Q2) for single-projector patching and 128 pairs for cross-model channel prediction. We retain only pairs for which the VLM answers correctly in both the factual and counterfactual conditions and the VLA's predicted action favors the intended target in each condition.

\subsection{Results on VLM-VLA-Bench}
\label{sec:vlm_results}

To study the relationship between VLM capabilities and VLA manipulation performance, we first use the selected tasks to evaluate several VLM capabilities relevant to manipulation. Table~\ref{tab:v2-vlm-task-input} reports the accuracy of 12 VLMs on ten tasks grouped into four capability categories. 

\textbf{VLM performance improves with model generation and scale.}
At 4B, Qwen3.5 achieves 43.58\% overall accuracy, 12.37 percentage points above Qwen3-VL (31.21\%). At 2B, Qwen3.5 (36.35\%) also outperforms InternVL3 (30.47\%) and the similarly sized SmolVLM2-2.2B (24.71\%). Among the 3B models, Qwen2.5-VL scores 28.43\%, which is higher than the earlier model PaliGemma-3B (25.28\%). Within Qwen3.5, accuracy increases from 36.35\% at 2B to 43.58\% at 4B and 44.64\% at 9B, with a larger gain from 2B to 4B than from 4B to 9B.

\textbf{Embodied VLMs rank higher on multi-view sequential inputs.}
Embodied VLMs show no consistent overall advantage over general-purpose models. However, on multi-view sequential inputs, which are common in VLA manipulation, three of the four embodied VLMs rank higher among the 12 models than they do on the benchmark as a whole (Table~\ref{tab:v2-vlm-task-input-full} ). Their stronger performance in this setting suggests that these models have some capabilities specialized for embodied manipulation. General-purpose benchmarks struggle to capture these capabilities due to the lack of tasks that use multi-view or sequential inputs and rely heavily on spatiotemporal information.

\begin{figure}[t]
  \centering
  \includegraphics[width=\columnwidth]{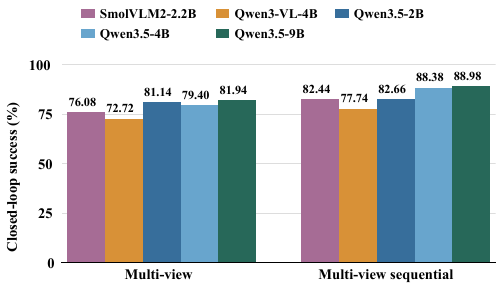}
  \caption{Closed-loop success on RoboTwin for five VLM backbones under two VLA training settings.}
  \label{fig:vla-success-by-input}
\end{figure}

\begin{table}[t]
\centering
\caption{Correlations between VQA accuracy and closed-loop success across five backbones. (SV $=$ single-view, MV $=$ multi-view, MVS $=$ multi-view sequential, All $=$ full benchmark)}
\label{tab:vlm-vla-correlation}
\small
\setlength{\tabcolsep}{2pt}
\begin{tabular*}{\columnwidth}{@{\extracolsep{\fill}}lrrrrrr@{}}
\toprule
VLA & \multicolumn{3}{c}{MV} & \multicolumn{3}{c}{MVS}\\
\cmidrule(lr){2-4}\cmidrule(l){5-7}
VQA & SV & MV & All & SV & MVS & All\\
\midrule
$r$    & 0.693 & 0.845 & 0.720 & 0.793 & 0.694 & 0.785\\
$\rho$ & 0.800  & 0.800  & 0.800  & 0.900  & 0.900  & 0.900\\
$p$    & 0.133 & 0.133 & 0.133 & 0.083 & 0.083 & 0.083\\
\bottomrule
\end{tabular*}
\end{table}

\subsection{Correlation Analysis}
\label{sec:vlm_vla_link}

We examine the statistical relationship between VLM capabilities and VLA performance by correlating VQA accuracy across manipulation tasks and input settings with closed-loop success on RoboTwin. Table~\ref{tab:v2-vlm-task-input-full}  reports VQA accuracy by input type, and Figure~\ref{fig:vla-success-by-input} shows closed-loop success for the corresponding multi-view and multi-view sequential policies. For each policy setting, Table~\ref{tab:vlm-vla-correlation} reports how closed-loop success on RoboTwin correlates across the five backbones with VQA accuracy on the single-view subset, the subset matching the policy's input type, and the full benchmark. For each comparison, we report Pearson's $r$, Spearman's $\rho$, and the two-sided exact $p$-value for $\rho$.

\textbf{VQA accuracy under the matching input setting is positively correlated with policy success across the five backbones.} At 4B parameters, Qwen3.5 outperforms Qwen3-VL on both VQA and policy success in both settings. Within the Qwen3.5 family, MVS accuracy and MVS policy success both increase from 2B to 4B to 9B. Since the same training configuration may suit different model sizes unequally, we also vary the action-head width (Appendix~\ref{sec:supplementary_experiments}). Under MV inputs, a wider action head raises the 4B policy's success rate from 79.40\% to 82.32\%, above the default 2B policy's 81.14\%.

For MV policies, closed-loop success has a stronger Pearson correlation with MV VQA accuracy than with single-view VQA accuracy ($r=0.845$ vs.\ $0.693$). This suggests that VLM capabilities on tasks requiring multiple views are more closely reflected in VLA action performance. However, the Pearson correlation between VQA accuracy and policy success under matching inputs is weaker for MVS than for MV ($r=0.694$ vs.\ $0.845$). Although adding visual history improves closed-loop success for all five backbones, this weaker association suggests that the current VLA paradigm may only partially capture the VLM's ability to reason about tasks that depend on temporal information when predicting actions.

\begin{table*}[t]
\centering
\caption{Single-projector patching by decoder layer. Mean $q$ is the fraction of the action difference recovered along the donor direction. Pairs gives the number of scene pairs (out of 16) with $q>0$ in both directions. Bold and underlining mark the layers with the highest and second-highest mean $q$, respectively, in both settings.}
\label{tab:projector-results}
\scriptsize
\begin{tabular*}{\textwidth}{@{\extracolsep{\fill}}ll*{8}{r}@{}}
\toprule
 & Layer & 0 & 2 & 4 & 6 & 8 & 10 & 12 & 14 \\
\midrule
Q1 & Mean $q$ & -0.0001 & 0.0000 & 0.0002 & 0.0010 & 0.0026 & 0.0014 & 0.0018 & 0.0062 \\
 & Pairs & 5 & 8 & 9 & 11 & 13 & 15 & 15 & 15 \\
Q2 & Mean $q$ & 0.0004 & -0.0002 & 0.0006 & 0.0010 & 0.0056 & 0.0026 & 0.0023 & 0.0222 \\
 & Pairs & 8 & 3 & 10 & 7 & 13 & 10 & 13 & 9 \\
\midrule
 & Layer & 16 & 18 & 20 & 22 & \underline{24} & 26 & \textbf{28} & 30 \\
\midrule
Q1 & Mean $q$ & 0.0092 & 0.0274 & 0.0611 & 0.1209 & 0.2035 & 0.1308 & 0.2369 & 0.1539 \\
 & Pairs & 15 & 15 & 16 & 16 & 16 & 16 & 16 & 16 \\
Q2 & Mean $q$ & 0.0139 & 0.0305 & 0.0922 & 0.1449 & 0.1495 & 0.1362 & 0.2383 & 0.1196 \\
 & Pairs & 12 & 11 & 16 & 16 & 16 & 15 & 16 & 15 \\
\bottomrule
\end{tabular*}
\end{table*}

\begin{figure}[t]
  \centering
  \includegraphics[width=\columnwidth]{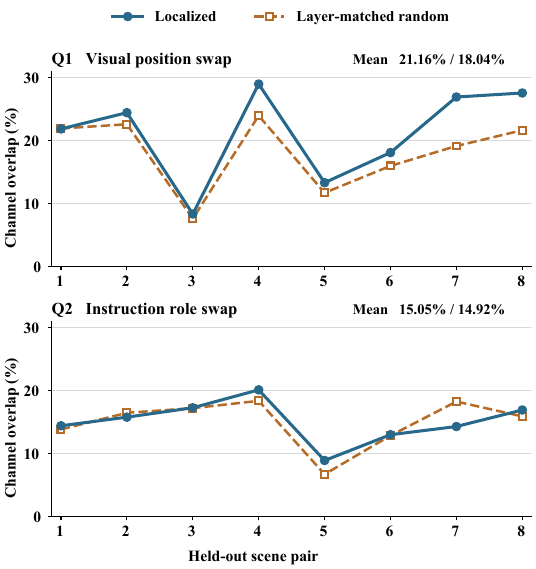}
  \caption{Overlap between predicted and observed VLA channels on eight held-out scene pairs for visual position swaps (Q1, top) and instruction role swaps (Q2, bottom). Panel means are given for localized and layer-matched random VLM channels, respectively. Random results average five independent fits.}
  \label{fig:channel-overlap}
\end{figure}

\subsection{Intervention Analysis}
\label{sec:intervention_results}

Across the evaluated backbones, our correlation analysis confirms that stronger pretrained VLM capabilities correspond to better downstream VLA manipulation performance.
We next ask whether these capabilities transfer through adaptation and thereby influence VLA action predictions. We address this question in two parts:

\textbf{Can internal VLM features shift a VLA's predicted action in a specific direction?}
Following Section~\ref{sec:intervention_analysis}, we run the VLA on both conditions of each factual--counterfactual pair and replace one projector output at a time with its counterpart from the opposite condition. For both visual position swaps (Q1) and instruction role swaps (Q2), the mean fraction of the action difference recovered along the donor direction stays below 0.031 through layer 18 and peaks at layer 28 (0.2369 for Q1 and 0.2383 for Q2; Table~\ref{tab:projector-results}). At layer 28, all 16 pairs in each setting shift toward the donor action in both directions. Thus, backbone features passed through a single projector can steer the predicted action toward its counterfactual counterpart, with the strongest effects in deeper layers.

\textbf{Do the internal representations underlying the selected VLM capabilities correspond to those involved in VLA action prediction?}
Following Section~\ref{sec:intervention_analysis}, we fit a linear map on 120 pairs per setting to predict action-sensitive VLA channel locations from VQA-sensitive VLM channel locations. On eight held-out pairs per setting, predicted and observed VLA channel sets overlap by 21.16\% on average for Q1 and 15.05\% for Q2. Refitting the map with layer-matched random VLM channels yields 18.04\% and 14.92\%, respectively (Figure~\ref{fig:channel-overlap}). Random VLM channels match the localized count in each layer of each pair; results average five independent fits. The localized channels also outperform the training-frequency baseline on seven of eight Q1 pairs and five of eight Q2 pairs. Thus, a linear map from channels associated with the selected VLM capability predicts where the VLA is sensitive to the corresponding action change more accurately on average than a map from random channels. This advantage is larger for visual position swaps than for instruction role swaps.

\section{Conclusion}

We studied whether stronger pretrained VLM capabilities translate into better closed-loop manipulation and whether representations associated with these capabilities remain involved in action prediction after VLA adaptation.
\textbf{VLM-VLA-Bench} reveals systematic capability differences across model generations, scales, and visual input settings. Newer and larger Qwen models generally achieve higher accuracy, while embodied VLMs rank more favorably on multi-view sequential inputs despite no consistent overall advantage.
Building on these measurements, \textbf{VLM-VLA-Analysis} shows that VQA accuracy under matching input settings is positively associated with closed-loop RoboTwin success across five backbones. Multi-view capabilities show a stronger correspondence with control than single-view capabilities. Counterfactual interventions further show that features transmitted through deep projectors can steer predicted actions toward their counterfactual counterparts, while VQA-sensitive VLM channels partially predict action-sensitive VLA channels beyond random baselines.
By connecting VLM capability measurements with downstream VLA behavior and internal representations after adaptation, VLM-VLA helps fill an empirical gap in understanding VLM-to-VLA capability transfer and provides insight into which capabilities anticipate manipulation performance and how capability-associated features contribute to action prediction.

\section*{LLM Usage Statement}
We used OpenAI Codex to assist with checking, revising, and polishing manuscript text, as well as reviewing implementation and analysis code and organizing experimental results. We used Qwen3.5-35B-A3B and OpenAI Codex to assist with data screening and annotation. For related work, citations, and figures, Codex was used to check and refine materials prepared by the authors.

The research ideas, hypotheses, experimental design, claims, and conclusions were formulated by the authors. All AI-assisted content, code, annotations, and analyses were reviewed and confirmed by the authors before inclusion in the manuscript. We only submit the full manuscript or major portions of it to OpenAI for reviewer-style feedback, and the authors take full responsibility for all submitted content.

{
    \small
    \bibliographystyle{ieeenat_fullname}
    \bibliography{main}
}


%
\clearpage
\setcounter{page}{1}
\setcounter{section}{5}
\maketitlesupplementary
\setcounter{table}{4}
\begin{table*}[t]
\centering
\caption{VLM accuracy (\%) by task and visual input type. SV, MV, SQ, and MVS denote single-view, multi-view, sequential, and multi-view sequential inputs. Each column pools examples by sample count. All covers all 11,376 examples. Bold and underlining denote the highest and second-highest distinct accuracies in each column.}
\label{tab:v2-vlm-task-input-full}
\scriptsize
\setlength{\tabcolsep}{2pt}
\begin{tabular*}{\textwidth}{@{\extracolsep{\fill}}l*{12}{c}@{}}
\toprule
Model & \multicolumn{3}{c}{RDP} & \multicolumn{3}{c}{RPL} & \multicolumn{2}{c}{CVM} & \multicolumn{2}{c}{VT} & \multicolumn{2}{c}{TCP} \\
 & SV & MV & MVS & SV & MV & MVS & MV & MVS & MV & MVS & SV & MV \\
\midrule
Qwen3.5-9B & \textbf{78.08} & \textbf{72.12} & \textbf{59.63} & \underline{33.33} & \textbf{36.56} & \textbf{28.23} & 83.45 & \textbf{76.67} & 18.99 & 22.09 & \textbf{89.67} & \textbf{89.97} \\
Qwen3.5-4B & \underline{75.80} & \underline{66.17} & \underline{45.34} & \textbf{35.35} & \underline{33.74} & \underline{27.15} & 76.98 & 68.33 & 22.37 & 21.63 & \underline{87.77} & \underline{87.92} \\
Qwen3.5-2B & 40.64 & 40.71 & 35.09 & 23.84 & 21.97 & 20.97 & \underline{83.81} & 60.56 & 23.16 & 24.40 & 75.82 & 84.06 \\
Qwen3-VL-4B & 23.06 & 23.79 & 27.02 & 19.80 & 16.52 & 20.43 & 23.74 & 53.89 & 25.94 & 26.01 & 53.80 & 48.07 \\
InternVL3-2B & 22.60 & 23.98 & 26.71 & 21.21 & 21.79 & 23.66 & \textbf{95.68} & \underline{76.11} & \textbf{27.53} & 25.32 & 31.79 & 31.36 \\
Qwen2.5-VL-3B & 22.15 & 28.25 & 24.22 & 14.55 & 16.17 & 20.70 & 48.20 & 21.67 & 23.66 & \underline{27.39} & 45.65 & 49.61 \\
PaliGemma-3B & 27.63 & 24.54 & 26.71 & 16.77 & 16.52 & 14.52 & 47.84 & 21.67 & 25.65 & 23.59 & 52.45 & 30.08 \\
SmolVLM2-2.2B & 24.66 & 23.79 & 25.16 & 9.90 & 11.07 & 11.02 & 26.62 & 38.33 & \underline{26.34} & 23.59 & 23.37 & 28.79 \\
HY-Embodied-0.5 & 36.76 & 34.76 & 34.78 & 24.04 & 21.79 & 17.47 & 42.81 & 31.67 & 22.86 & 23.82 & 73.37 & 70.69 \\
RoboBrain2.0-7B & 27.85 & 25.28 & 37.27 & 13.33 & 13.71 & 18.82 & 35.61 & 52.78 & 25.35 & 25.09 & 40.76 & 46.79 \\
Embodied-R1-3B & 22.83 & 27.51 & 31.68 & 15.56 & 15.99 & 20.43 & 62.95 & 26.11 & 23.26 & 25.20 & 32.07 & 43.19 \\
Cosmos-Reason1-7B & 25.80 & 26.39 & 29.50 & 10.71 & 12.13 & 16.67 & 30.58 & 42.78 & 23.26 & \textbf{28.77} & 26.63 & 30.08 \\
\bottomrule
\end{tabular*}\par
\begin{tabular*}{\textwidth}{@{\extracolsep{\fill}}l*{17}{c}@{}}
\toprule
Model & \multicolumn{3}{c}{TD} & \multicolumn{3}{c}{NSP} & \multicolumn{3}{c}{LHP} & \multicolumn{4}{c}{PR} & \multicolumn{2}{c}{LER} & \multicolumn{2}{c}{Overall} \\
 & SV & MV & MVS & SV & SQ & MVS & SV & SQ & MVS & SV & MV & SQ & MVS & SQ & MVS & MVS & All \\
\midrule
Qwen3.5-9B & \textbf{50.12} & \underline{43.55} & \textbf{39.59} & \underline{36.60} & \underline{40.47} & 37.64 & \textbf{78.97} & \textbf{81.25} & \underline{74.16} & 33.33 & \textbf{34.53} & 24.10 & 33.62 & \textbf{42.00} & 36.18 & \textbf{36.83} & \textbf{44.64} \\
Qwen3.5-4B & \textbf{50.12} & \textbf{43.95} & \underline{37.56} & \textbf{38.56} & \textbf{42.04} & \underline{41.67} & \underline{75.11} & \underline{72.92} & \textbf{75.28} & 26.76 & 32.90 & \textbf{30.12} & \underline{34.35} & 35.54 & \underline{38.24} & \underline{35.79} & \underline{43.58} \\
Qwen3.5-2B & 40.18 & 37.90 & 37.06 & 31.37 & 32.11 & 37.07 & 44.64 & 37.50 & 42.70 & \underline{35.68} & \underline{33.88} & \underline{28.71} & 30.71 & 33.92 & 33.97 & 31.89 & 36.35 \\
Qwen3-VL-4B & 27.48 & 28.23 & 31.47 & 31.81 & 33.42 & \textbf{42.24} & 62.23 & 65.62 & 71.91 & \underline{35.68} & 31.92 & 22.49 & 22.42 & \underline{40.09} & \textbf{40.29} & 31.70 & 31.21 \\
InternVL3-2B & 35.57 & 28.23 & 21.32 & 27.45 & 26.89 & 25.86 & 45.92 & 43.75 & 41.57 & \textbf{36.62} & 31.92 & 22.89 & 25.18 & 33.92 & 33.97 & 29.49 & 30.47 \\
Qwen2.5-VL-3B & \underline{41.34} & 29.44 & 27.92 & 28.10 & 25.85 & 30.46 & 47.64 & 52.08 & 55.06 & 30.05 & 28.01 & 18.88 & 21.40 & 27.17 & 33.68 & 27.19 & 28.43 \\
PaliGemma-3B & 33.49 & 26.61 & 24.37 & 22.44 & 25.33 & 23.85 & 29.18 & 27.08 & 24.72 & 32.39 & 28.01 & 23.90 & 25.18 & 18.80 & 18.82 & 22.38 & 25.28 \\
SmolVLM2-2.2B & 22.86 & 25.40 & 22.84 & 27.02 & 26.37 & 26.15 & 26.18 & 33.33 & 28.09 & 30.05 & 26.38 & 25.90 & 33.48 & 23.20 & 33.38 & 27.08 & 24.71 \\
HY-Embodied-0.5 & 37.18 & 27.42 & 27.92 & 30.28 & 32.38 & 36.78 & 42.92 & 35.42 & 41.57 & 24.41 & 26.06 & 28.11 & \textbf{36.68} & 24.08 & 27.50 & 29.38 & 32.06 \\
RoboBrain2.0-7B & 34.18 & 28.23 & 31.47 & 29.85 & 24.80 & 32.47 & 67.81 & 56.25 & 64.04 & 19.72 & 19.54 & 20.88 & 33.92 & 33.92 & 33.97 & 32.02 & 29.76 \\
Embodied-R1-3B & 30.48 & 34.27 & 31.47 & 25.71 & 26.63 & 29.89 & 58.37 & 58.33 & 57.30 & 23.00 & 18.24 & 19.28 & 21.25 & 25.26 & 32.21 & 27.40 & 27.59 \\
Cosmos-Reason1-7B & 32.79 & 29.84 & 31.98 & 30.94 & 31.33 & 35.06 & 51.07 & 53.12 & 62.92 & 32.39 & 31.92 & 28.11 & 31.30 & 33.92 & 33.97 & 31.28 & 28.73 \\
\bottomrule
\end{tabular*}\par
\end{table*}

\section{Detailed evaluation results}
\label{sec:detailed_evaluation_results}
\subsection{Detailed VLM benchmark results}
\label{sec:detailed_vlm_results}
Table~\ref{tab:v2-vlm-task-input-full} reports the accuracy of 12 VLMs on the ten benchmark tasks under their available visual input settings. Each cell pools examples by sample count. All pools all 11,376 questions across single-view, multi-view, sequential, and multi-view sequential inputs.
The task abbreviations in Tables~\ref{tab:v2-vlm-task-input-full} and~\ref{tab:v2-vlm-input-gain-vs-single} are RDP: Relative Distance Perception; RPL: Relative Position Localization; CVM: Cross-View Matching; VT: Viewpoint Translation; TCP: Task-Centric Perception; TD: Trajectory Decision; NSP: Next-Step Planning; LHP: Long-Horizon Planning; PR: Progress Recognition; LER: Low-Level Error Recognition.

Table~\ref{tab:v2-vlm-input-gain-vs-single} compares accuracy across input-type subsets within the same task, using single-view accuracy as the reference. Differences vary across tasks and models. These subsets need not contain identical questions, so the differences do not isolate the causal effect of adding views or frames.
%

% Requires booktabs, graphicx, and colortbl.
\begin{table*}[t]
\centering
\caption{Accuracy differences (percentage points) relative to single-view (SV) inputs within each task. MV, SQ, and MVS denote multi-view, sequential, and multi-view sequential inputs. Mean averages the eight MV/SQ comparisons; the final row averages each column across models. Differences are computed from exact correct-answer counts before rounding.}
\label{tab:v2-vlm-input-gain-vs-single}
\scriptsize
\setlength{\tabcolsep}{2pt}
\renewcommand{\arraystretch}{1.12}
\resizebox{\textwidth}{!}{%
\begin{tabular}{@{}l*{15}{r}@{}}
\toprule
& \multicolumn{9}{c}{MV/SQ relative to SV}
& \multicolumn{6}{c}{MVS relative to SV} \\
\cmidrule(lr){2-10}\cmidrule(lr){11-16}
Model & LHP & NSP & PR & PR & RDP & RPL & TCP & TD & Mean
& RDP & RPL & TD & NSP & LHP & PR \\
& SQ & SQ & MV & SQ & MV & MV & MV & MV &
& MVS & MVS & MVS & MVS & MVS & MVS \\
\midrule
\rowcolor[gray]{0.95}
\multicolumn{16}{c}{\textbf{General VLMs}} \\
\midrule
Qwen3.5-9B & +2.28 & +3.87 & +1.19 & -9.24 & -5.96 & +3.22 & +0.30 & -6.57 & -1.36 & -18.45 & -5.11 & -10.52 & +1.04 & -4.81 & +0.29 \\
Qwen3.5-4B & -2.19 & +3.47 & +6.14 & +3.36 & -9.63 & -1.61 & +0.15 & -6.16 & -0.81 & -30.46 & -8.20 & -12.55 & +3.10 & +0.17 & +7.59 \\
Qwen3.5-2B & -7.14 & +0.74 & -1.80 & -6.97 & +0.07 & -1.87 & +8.25 & -2.28 & -1.38 & -5.55 & -2.87 & -3.13 & +5.70 & -1.94 & -4.97 \\
Qwen3-VL-4B & +3.39 & +1.61 & -3.76 & -13.19 & +0.73 & -3.28 & -5.73 & +0.74 & -2.43 & +3.96 & +0.63 & +3.99 & +10.43 & +9.68 & -13.26 \\
InternVL3-2B & -2.17 & -0.56 & -4.70 & -13.73 & +1.37 & +0.58 & -0.43 & -7.34 & -3.37 & +4.11 & +2.44 & -14.25 & -1.59 & -4.35 & -11.44 \\
Qwen2.5-VL-3B & +4.44 & -2.26 & -2.03 & -11.17 & +6.11 & +1.62 & +3.96 & -11.90 & -1.40 & +2.08 & +6.15 & -13.42 & +2.36 & +7.42 & -8.65 \\
PaliGemma-3B & -2.10 & +2.89 & -4.38 & -8.50 & -3.09 & -0.25 & -22.37 & -6.87 & -5.58 & -0.92 & -2.25 & -9.12 & +1.41 & -4.47 & -7.21 \\
SmolVLM2-2.2B & +7.15 & -0.64 & -3.66 & -4.14 & -0.87 & +1.17 & +5.42 & +2.54 & +0.87 & +0.50 & +1.12 & -0.02 & -0.87 & +1.91 & +3.43 \\
\midrule
\rowcolor[gray]{0.95}
\multicolumn{16}{c}{\textbf{Embodied VLMs}} \\
\midrule
HY-Embodied-0.5 & -7.50 & +2.09 & +1.65 & +3.70 & -2.00 & -2.25 & -2.68 & -9.76 & -2.09 & -1.98 & -6.57 & -9.26 & +6.50 & -1.35 & +12.27 \\
RoboBrain2.0-7B & -11.56 & -5.04 & -0.17 & +1.17 & -2.58 & +0.37 & +6.03 & -5.95 & -2.22 & +9.41 & +5.48 & -2.71 & +2.62 & -3.77 & +14.20 \\
Embodied-R1-3B & -0.04 & +0.92 & -4.76 & -3.73 & +4.68 & +0.44 & +11.12 & +3.79 & +1.55 & +8.85 & +4.87 & +0.99 & +4.18 & -1.07 & -1.75 \\
Cosmos-Reason1-7B & +2.05 & +0.39 & -0.47 & -4.28 & +0.59 & +1.42 & +3.45 & -2.96 & +0.02 & +3.70 & +5.96 & -0.81 & +4.12 & +11.85 & -1.10 \\
\midrule
\textbf{Mean across models}
& \textbf{-1.11} & \textbf{+0.62} & \textbf{-1.40}
& \textbf{-5.56} & \textbf{-0.88} & \textbf{-0.04}
& \textbf{+0.62} & \textbf{-4.39} & \textbf{-1.52}
& \textbf{-2.06} & \textbf{+0.14} & \textbf{-5.90}
& \textbf{+3.25} & \textbf{+0.77} & \textbf{-0.88} \\
\bottomrule
\end{tabular}%
}
\end{table*}

\begin{table}[!h]
  \centering
  \caption{Language-backbone depth and width of the five VLMs.
  Depth denotes the number of decoder blocks;
  width denotes the hidden-state dimension.
  Vision encoders, multimodal projectors, and action heads
  are excluded.}
  \label{tab:vlm-backbone-depth-width}
  \begin{tabular}{@{}lrr@{}}
    \toprule
    Model & Depth & Hidden size \\
    \midrule
    Qwen3.5-2B    & 24 & 2048 \\
    Qwen3.5-4B    & 32 & 2560 \\
    Qwen3.5-9B    & 32 & 4096 \\
    Qwen3-VL-4B   & 36 & 2560 \\
    SmolVLM2-2.2B & 24 & 2048 \\
    \bottomrule
  \end{tabular}
\end{table}

\subsection{Task-level VLA success rates}
\label{sec:detailed_vla_results}
Tables~\ref{tab:robotwin-success-mv} and~\ref{tab:robotwin-success-mvs} report task-level closed-loop success for MV and MVS policies, respectively. All checkpoints are evaluated at 450k training steps on 50 randomized RoboTwin tasks, with 100 episodes per task. The final row is the unweighted mean across tasks.

Table~\ref{tab:vlm-backbone-depth-width} summarizes the depth and hidden-state dimension of the five language backbones.

\begin{figure}[h]
  \centering
  \setcounter{figure}{5}
  \includegraphics[width=\linewidth]
    {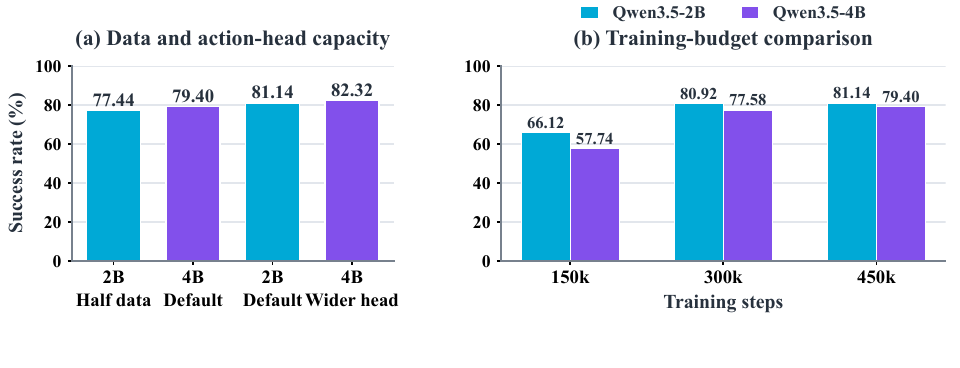}
  \caption{
    Supplementary experiments.
    (a) Data and action-head capacity.
    (b) Training budget.
    All configurations are evaluated on 50 RoboTwin
    tasks with 100 trials per task.
  }
  \label{fig:supplementary-experiments}
\end{figure}

\subsection{Supplementary experiments on VLA training}
\label{sec:supplementary_experiments}

For MV policies, to better understand why stronger VLM performance does not consistently translate into higher VLA success within the same model family, we examine the roles of training data, action-head capacity, and training budget. Figure~\ref{fig:supplementary-experiments}(a) compares four configurations at 450k training steps. Reducing the Qwen3.5-2B training set from 550 to 275 demonstrations per task lowers success from 81.14\% to 77.44\%. Conversely, increasing the Qwen3.5-4B action-head width from 1,024 to 1,536 improves success from 79.40\% to 82.32\%, reversing its ordering relative to the default 2B policy. Figure~\ref{fig:supplementary-experiments}(b) compares the default 2B and 4B policies at 150k, 300k, and 450k steps. Their success-rate gap decreases from 8.38 to 3.34 and then 1.74 percentage points.

These results suggest that the benefits of larger backbones depend partly on action-head capacity, training data, and optimization budget.

\begin{table*}[t]
\centering
\caption{Shared training settings and visual-input configurations for the ten VLA policies.}
\label{tab:vla-training-config}
\footnotesize
\setlength{\tabcolsep}{5pt}
\renewcommand{\arraystretch}{1.05}
\begin{tabular*}{\textwidth}{@{\extracolsep{\fill}}lll@{}}
\toprule
Setting & MV & MVS \\
\midrule
Training mixture & \multicolumn{2}{l}{RoboTwin, 50 tasks} \\
Images per observation & 3 views at the current time & 3 views at each of 3 time points \\
Temporal offsets (seconds) & $[0]$ & $[-1,-0.5,0]$ \\
Training updates / seed & \multicolumn{2}{l}{450,000 / 42} \\
Fine-tuning scope & \multicolumn{2}{l}{Backbone, projectors, and action model; no frozen modules} \\
Optimizer & \multicolumn{2}{l}{AdamW; $\beta=(0.9,0.95)$, $\epsilon=10^{-8}$, weight decay $10^{-8}$} \\
Learning rates & \multicolumn{2}{l}{VLM interface: $10^{-5}$; projectors and action model: $10^{-4}$} \\
Schedule & \multicolumn{2}{l}{Cosine decay; 5,000 warm-up updates; minimum LR $5\times10^{-7}$} \\
Gradient norm clipping & \multicolumn{2}{l}{1.0} \\
Effective global batch size & \multicolumn{2}{l}{64} \\
Action representation & \multicolumn{2}{l}{Absolute joint positions; horizon 50; dimension 14} \\
Action-model width & \multicolumn{2}{l}{1,024; 16 attention heads of dimension 64} \\
Action-model depth & \multicolumn{2}{l}{Matches the backbone language-model depth} \\
Normalization / dropout & \multicolumn{2}{l}{AdaNorm / 0.2; final dropout enabled} \\
Flow-time parameters & \multicolumn{2}{l}{$(\alpha,\beta,s)=(1.5,1.0,0.999)$; 1,000 timestep buckets} \\
Training repetitions / inference steps & \multicolumn{2}{l}{8 / 4} \\
\bottomrule
\end{tabular*}
\end{table*}

\subsection{VLA training details}
\label{sec:vla_training_details}

We adapt five pretrained VLM backbones using the PI-v3 architecture and the same 50-task RoboTwin training mixture. For each backbone, we train one MV policy and one MVS policy for 450,000 updates. The backbone, layerwise projectors, and action model are jointly optimized without freezing modules. Table~\ref{tab:vla-training-config} summarizes the shared settings and the differences between the two input settings.

MV policies receive three synchronized camera views and an instruction. MVS policies receive the same three views at three time points, with frame offsets $[-30,-15,0]$ at 30 fps, corresponding to $[-1,-0.5,0]$ seconds. Thus, an MVS observation contains nine images ordered from the earliest to the latest time point, with a fixed camera order within each time point. Proprioceptive state is not included in the policy inputs. The configured image size in the data loader is $224\times224$; backbone-specific image processing is retained, including a longest-edge setting of 384 and disabled image splitting for SmolVLM2.

Layerwise backbone features are projected into the 1,024-dimensional action-model space and condition an Action-DiT whose depth matches the backbone's language-model depth. Its blocks interleave cross-attention to VLM features with self-attention over action tokens. The model predicts normalized chunks of 50 absolute joint-position commands, each with 14 dimensions. During training, target chunks are repeated eight times for flow-matching noise and time sampling; inference uses four integration steps.

\begin{figure*}[t]
\centering
\includegraphics[width=\textwidth]{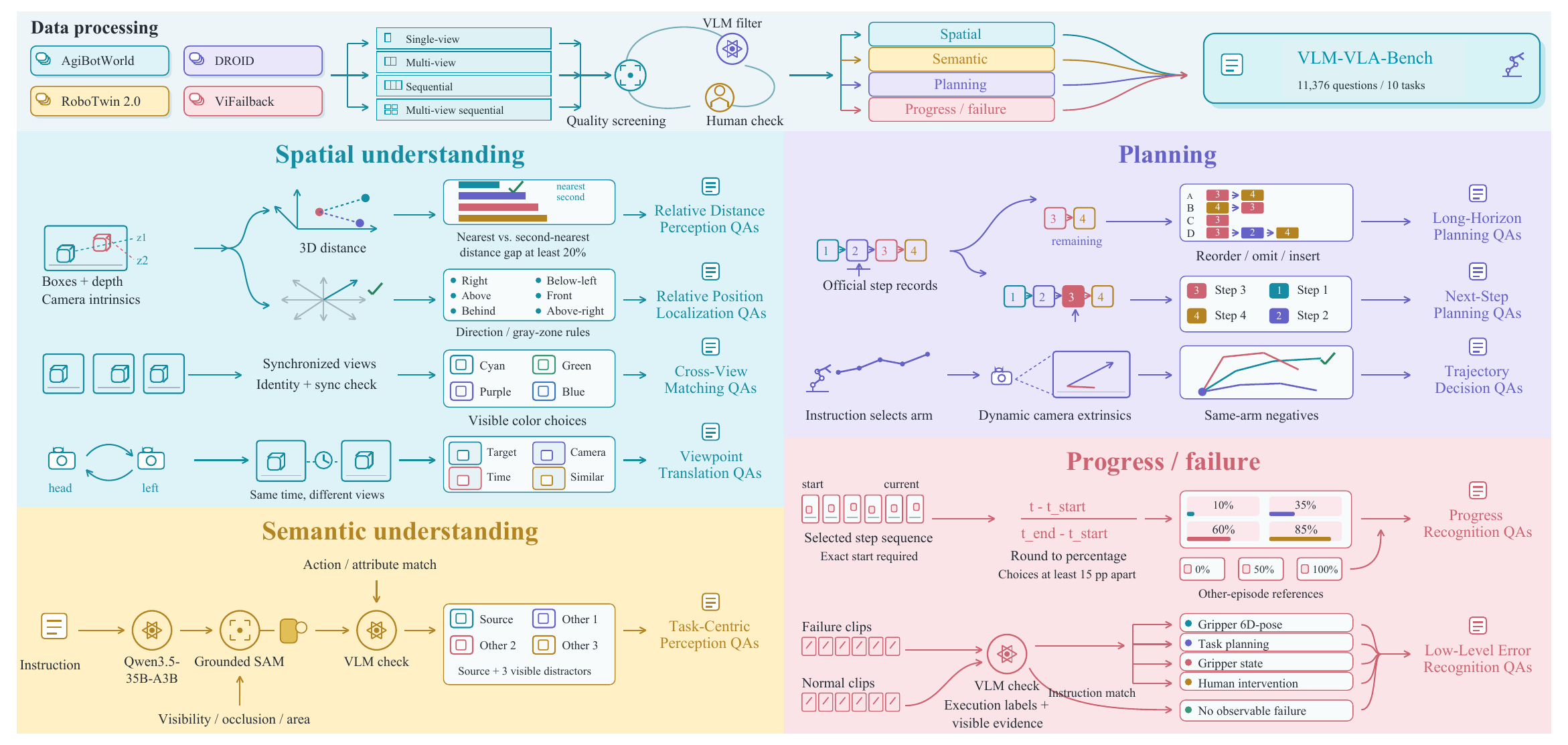}
\caption{Question construction for representative examples in VLM-VLA-Bench.}
\label{fig:benchmark_construction_appendix}
\end{figure*}

\section{Detailed correlation analysis}
\label{sec:detailed_correlation_results}

\subsection{Detailed correlation results}
\begin{figure*}[t]
\centering
\includegraphics[width=\textwidth]{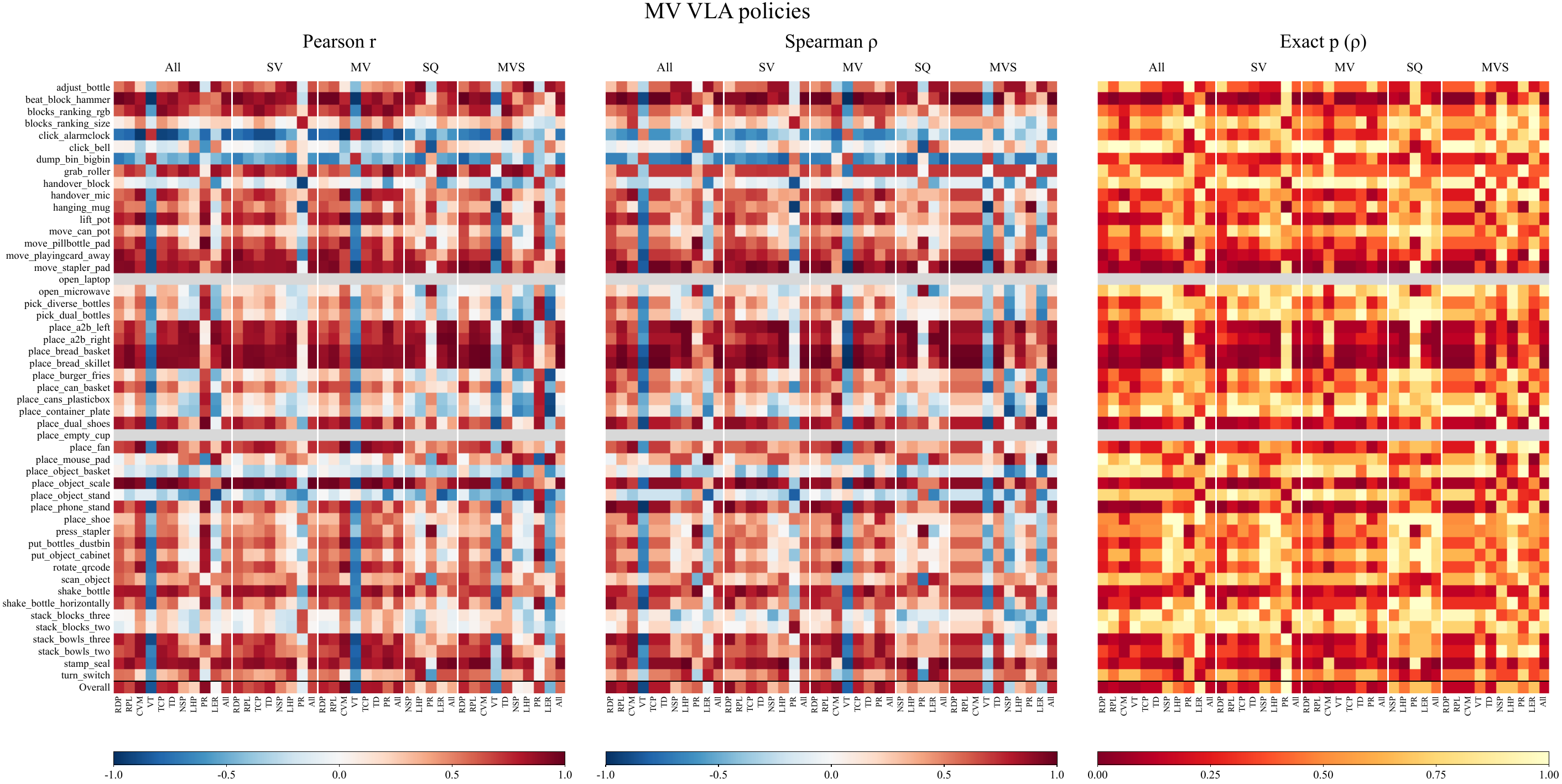}
\caption{Task-level correlations for MV VLA policies across five backbones. Panels show Pearson's $r$, Spearman's $\rho$, and the two-sided exact $p$-value for $\rho$. Rows are RoboTwin tasks; columns are VQA tasks grouped by input type. The final row uses mean success over 50 RoboTwin tasks; the final column within each group pools VQA questions by sample count. Gray indicates undefined correlations.}
\label{fig:corr-detail-mv}
\end{figure*}

\begin{figure*}[t]
\centering
\includegraphics[width=\textwidth]{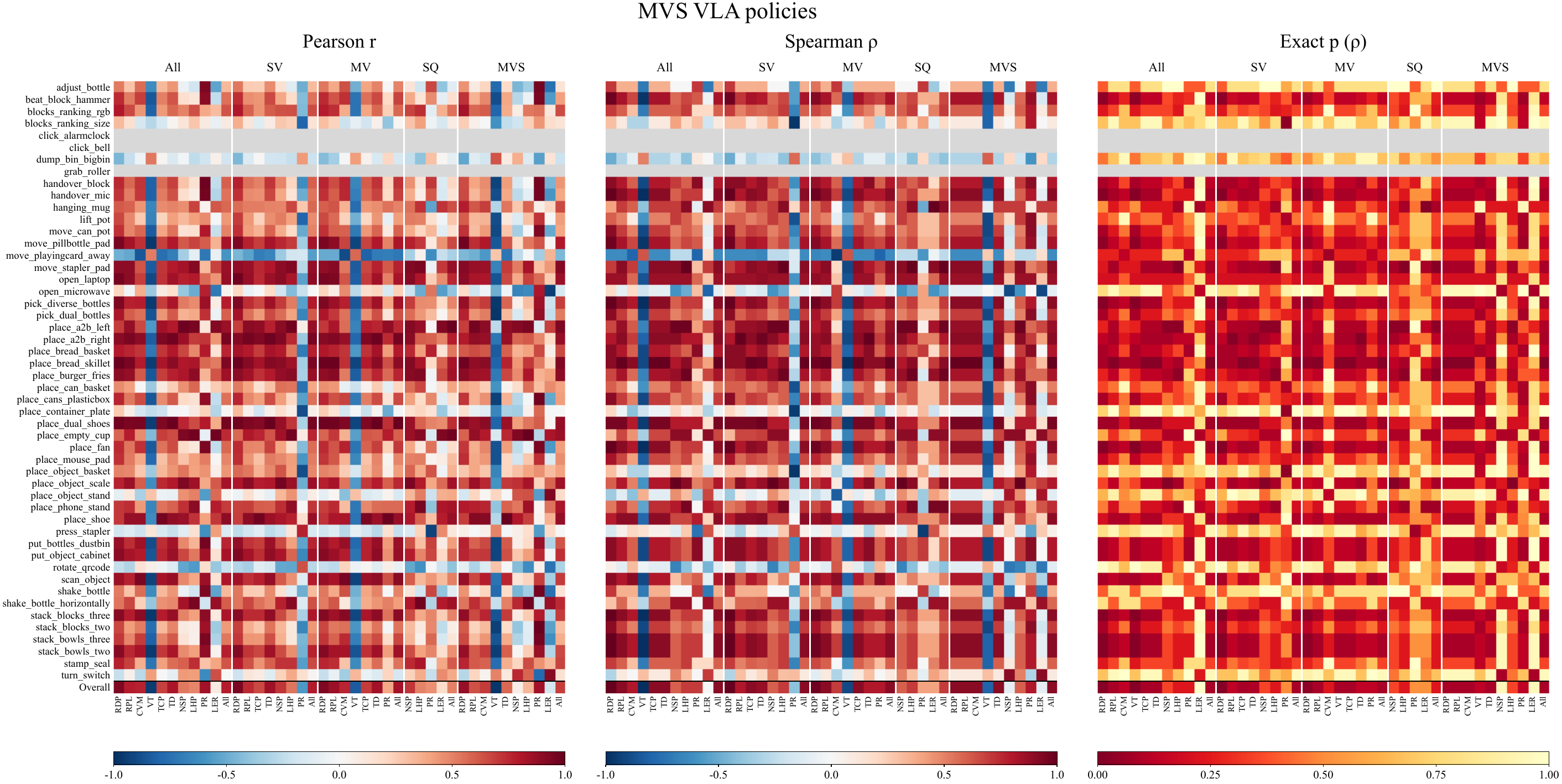}
\caption{Task-level correlations for MVS VLA policies across five backbones. Panels, task ordering, input groups, aggregation rules, and color scales follow Figure~\ref{fig:corr-detail-mv}.}
\label{fig:corr-detail-mvs}
\end{figure*}

To further examine how the relationship between VLM capabilities and VLA performance depends on visual inputs and manipulation tasks, we extend the correlation analysis to individual VQA and RoboTwin tasks. Figures~\ref{fig:corr-detail-mv} and~\ref{fig:corr-detail-mvs} report results for MV and MVS policies, respectively. Each figure contains Pearson's $r$, Spearman's $\rho$, and the two-sided exact permutation $p$-value for $\rho$, computed across the five matched backbones. Rows correspond to RoboTwin tasks, and columns correspond to VQA tasks grouped by input type. The Overall row averages success over 50 RoboTwin tasks, while Overall within each column group pools VQA questions by sample count. Gray cells indicate undefined correlations due to zero variance.
For readable numerical results, the accompanying spreadsheet \texttt{correlation\_results.xlsx} provides all entries underlying both heatmaps in separate MV and MVS worksheets, indexed by RoboTwin task, VQA input type, and VQA task. Each entry lists Pearson's $r$, Spearman's $\rho$, and the exact $p$-value; undefined entries are explicitly marked.

\textbf{Temporal capabilities are more closely associated with history-conditioned control.}
For MV policies, overall closed-loop success is less strongly correlated with SQ and MVS VQA accuracy ($r=0.373$ and $0.577$) than with MV accuracy ($r=0.845$). With historical frames included in the policy input, the correlations with SQ and MVS accuracy increase to $r=0.502$ and $0.694$, respectively; the corresponding rank correlations also increase from $0.50$ to $0.70$ and from $0.80$ to $0.90$. Together with the higher success rates of MVS policies, these results support the interpretation that policies use temporal information and that VLM temporal capabilities are better reflected in action performance when visual history is available.

\textbf{Benchmark scores better reflect performance under joint multi-view and temporal inputs.}
Across all four VQA input types, scores have higher rank correlations with MVS policy success than with MV policy success. Pooled benchmark accuracy follows the same pattern, with Pearson correlation increasing from $0.720$ to $0.785$ and Spearman correlation from $0.80$ to $0.90$. Pearson correlations also increase for SV, SQ, and MVS scores, while the correlation for MV scores remains similar ($0.845$ versus $0.835$). Thus, across the evaluated backbones, the benchmark provides a more consistent ranking of downstream performance under the higher-performing MVS configuration. This suggests that VLM-VLA-Bench can better characterize a VLM's potential as a VLA backbone when adaptation jointly uses multiple views and historical frames.

\subsection{Comparison with existing VLM capability evaluations}
\label{sec:external-correlation}

To examine whether our benchmark better reflects downstream VLA performance beyond our own training setting, we compare it with existing VLM capability evaluations. Given computational constraints, we reuse the published VLA results from VLM4VLA~\citep{vlm4vla} and evaluate the corresponding pretrained backbones on VLM-VLA-Bench. We compare against both the general-capability measure used in VLM4VLA and RoboBench~\citep{robobench}, a benchmark designed to assess VLM capabilities in embodied settings that also relates its scores to these published VLA results.

The nine backbones are Qwen2.5-VL-3B/7B-Instruct, Qwen3-VL-2B/4B/8B/30B-A3B-Instruct, PaliGemma-3B-pt-224, PaliGemma2-3B-pt-224, and Kosmos-2-patch14-224. The eight-model comparison excludes Kosmos-2 because its RoboBench score is unavailable. The downstream measure is the published average number of completed tasks on CALVIN ABC-D. VLM4VLA's general score averages officially reported multimodal benchmark results for Qwen models and uses specialized evaluation scores with downweighting for PaliGemma and Kosmos~\citep{vlm4vla}; we retain its published correlation for this measure.

Table~\ref{tab:external-correlation} compares the evaluations using matched model cohorts. Our overall accuracy has a higher Pearson correlation than the general-capability measure used in VLM4VLA ($0.8991$ versus $0.839$ across nine backbones). On the eight backbones shared with RoboBench, it also exceeds RoboBench's strongest reported dimension in this setting in both Pearson and Spearman correlation ($r=0.9113$, $\rho=0.7381$ versus $r=0.8845$, $\rho=0.4762$). Our MVS accuracy further yields $r=0.9409$.

\begin{table*}[t]
\centering
\caption{VQA task separability before and after VLA adaptation (\%). Scores summarize leave-one-out nearest-centroid accuracy over relative depths $d\in\{0.25,0.50,0.75,1.00\}$ as $[S(0.25)+2S(0.50)+2S(0.75)+S(1.00)]/6$, the normalized trapezoidal area. Changes are in percentage points.}
\label{tab:task-separability-prepost}
\small
\setlength{\tabcolsep}{9pt}
\begin{tabular}{lrrrrrr}
\toprule
& \multicolumn{3}{c}{Visual representations} & \multicolumn{3}{c}{Language representations} \\
\cmidrule(lr){2-4}\cmidrule(lr){5-7}
Backbone & Before & After & Change & Before & After & Change \\
\midrule
SmolVLM2-2.2B & 67.76 & 58.91 & $-8.85$ & 95.42 & 90.83 & $-4.58$ \\
Qwen3-VL-4B & 54.32 & 59.22 & $+4.90$ & 86.88 & 72.14 & $-14.74$ \\
Qwen3.5-2B & 68.65 & 55.78 & $-12.86$ & 98.07 & 94.58 & $-3.49$ \\
Qwen3.5-4B & 66.30 & 54.01 & $-12.29$ & 98.07 & 92.50 & $-5.57$ \\
Qwen3.5-9B & 69.64 & 52.19 & $-17.45$ & 98.49 & 85.47 & $-13.02$ \\
\bottomrule
\end{tabular}
\end{table*}

\begin{table}[t]
\centering
\caption{Correlation between VLM capability scores and external downstream VLA performance. Columns distinguish the eight shared backbones and all nine VLM4VLA backbones. Bold and underline mark the highest and second-highest values in each column; -- indicates unavailable results.}
\label{tab:external-correlation}
\small
\setlength{\tabcolsep}{2pt}
\begin{tabular*}{\linewidth}{@{\extracolsep{\fill}}lrrr@{}}
\toprule
& \multicolumn{2}{c}{8 backbones} & 9 backbones \\
\cmidrule(lr){2-3}\cmidrule(l){4-4}
Evaluation & $r$ & $\rho$ & $r$ \\
\midrule
VLM4VLA (general)~\citep{vlm4vla} & -- & -- & \underline{0.839} \\
RoboBench (object)~\citep{robobench} & 0.8845 & 0.4762 & -- \\
Ours (All) & \underline{0.9113} & \textbf{0.7381} & \textbf{0.8991} \\
Ours (MVS) & \textbf{0.9409} & \underline{0.7306} & -- \\
\bottomrule
\end{tabular*}
\end{table}

These results suggest that VLM-VLA-Bench provides a more informative indicator of downstream VLA performance in this comparison setting. This finding is consistent with our benchmark design: tasks target capabilities relevant to manipulation, while multi-view and sequential observations assess the integration of spatial and temporal evidence. Together, these choices align capability evaluation more closely with the information required for action generation.

\subsection{Task separability and VLA performance}

Beyond relating VQA accuracy to VLA success, we examine how VLM representations distinguish different tasks, providing a complementary perspective on model capabilities and their association with downstream success.

\textbf{Measuring task separability.}
Following prior work on nearest-centroid classification of VLM representations~\citep{vompa2026beyond}, we evaluate visual and language representations at four relative depths: 25\%, 50\%, 75\%, and 100\%. We use 320 task-balanced VQA samples, with 32 samples from each of ten tasks.

We extract the language decoder's returned hidden states at layer $\ell=\operatorname{round}(dL)$, where $L$ is its total number of layers and $d$ is the relative depth. Each forward pass uses the images and VQA prompt without answer tokens. Visual representations are the mean hidden states over all valid image-token positions. Language representations are the mean over the remaining non-padding prompt tokens, including native chat-template control tokens. We use the same inputs, layer selection, and pooling rules before and after adaptation.

For sample $i$ with task label $y_i$, let $\widetilde{x}_{i,d}$ be its representation at relative depth $d$, centered across samples and unit-normalized. Let $\widehat{\mu}_{c,d}^{(-i)}$ be the unit-normalized centroid of task $c$, computed with sample $i$ excluded. We assign each sample to the centroid with the highest cosine similarity and define task separability as classification accuracy:
\begin{equation}
\begin{aligned}
\widehat{y}_{i,d}
&= \operatorname*{arg\,max}_{c}
\left\langle
\widetilde{x}_{i,d},
\widehat{\mu}_{c,d}^{(-i)}
\right\rangle, \\
S(d)
&= \frac{1}{n}\sum_{i=1}^{n}
\mathbb{I}\!\left[\widehat{y}_{i,d}=y_i\right].
\end{aligned}
\end{equation}
Here, $n$ is the number of samples and $\mathbb{I}$ is the indicator function. Since both vectors are unit-normalized, their inner product equals cosine similarity. We correlate both $S(d)$ and its normalized trapezoidal area over the four depths with the corresponding MV policies' closed-loop success rates across the five backbones.

\begin{figure*}[t]
  \centering
  \includegraphics[width=\textwidth]
    {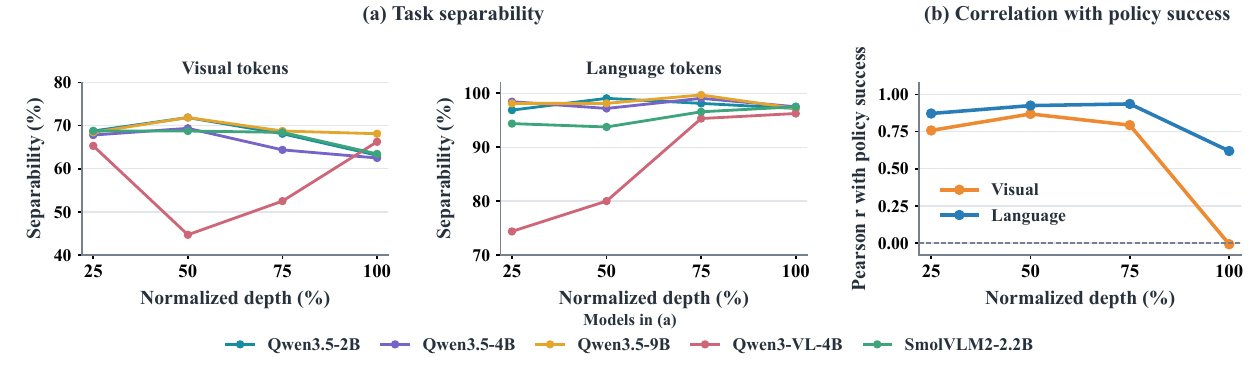}

  \caption{
    Task separability and its association with downstream policy success.
(a) Visual and language task separability across four normalized
depths for five pretrained VLMs.
(b) Pearson correlations between task separability and RoboTwin
policy success.
  }
  \label{fig:interpretability}
\end{figure*}

\textbf{Association with closed-loop success.}
The depth-aggregated scores are positively associated with success (visual: $\rho=0.90$; language: $\rho=0.975$). Figure~\ref{fig:interpretability}(b) shows that the association is strongest at intermediate depths. For visual representations, both Pearson and Spearman correlations peak at 50\% depth ($r=0.869$, $\rho=0.975$). For language representations, Pearson correlation peaks at 75\% depth ($r=0.936$), while Spearman correlation reaches $\rho=0.90$ at both 50\% and 75\%. Both modalities exhibit weaker correlations at the final layer.

During execution, a manipulation policy may need spatial understanding, target identification, planning, and progress assessment---capabilities probed by different VQA tasks. The observed association suggests that representations that better distinguish these task-related cues may help policies respond to changing execution demands, contributing to higher closed-loop success.

\begin{figure*}[t]
    \centering
    \includegraphics[width=\linewidth]
    {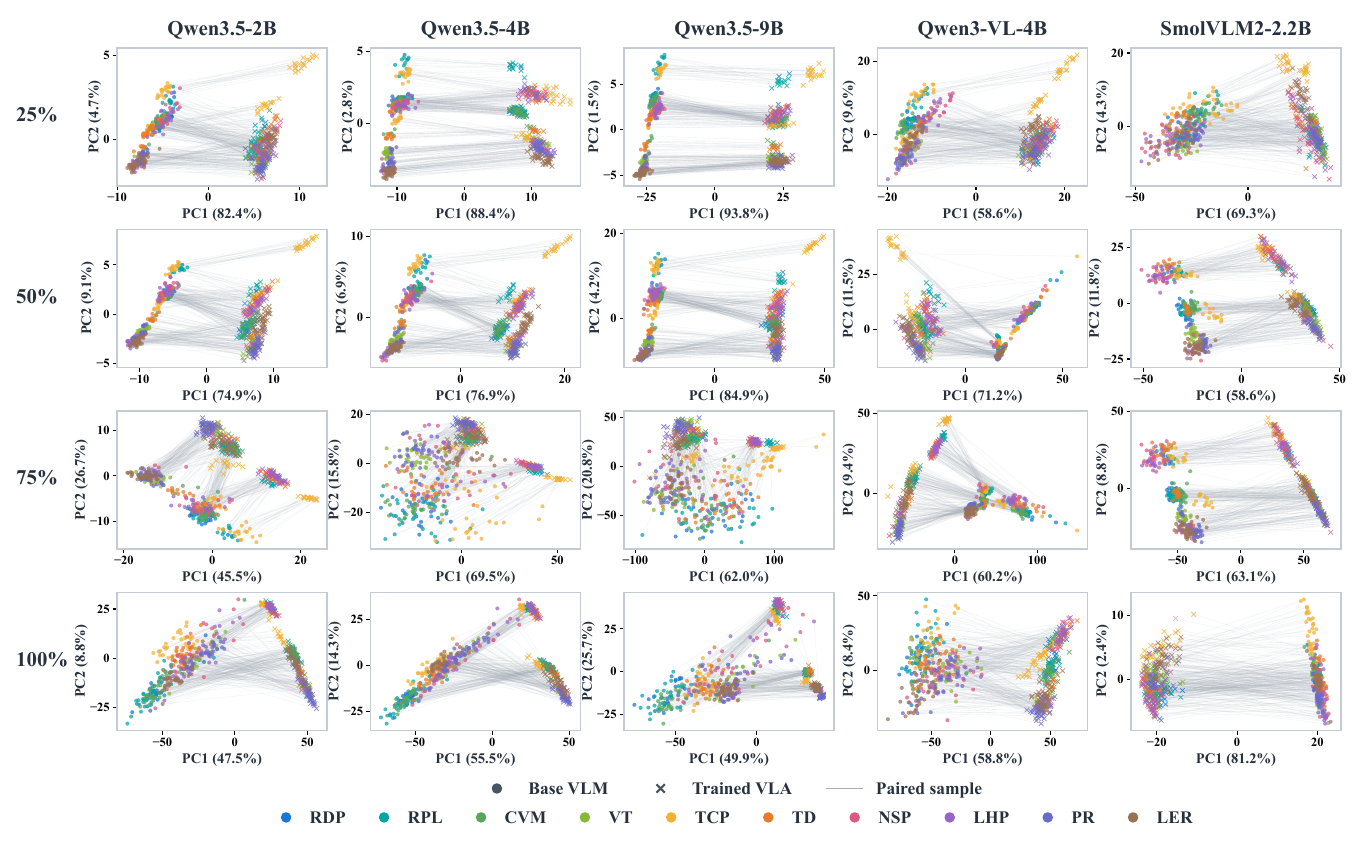}
    \caption{
    PCA visualization of visual representations before
    and after policy training.
    Circles and crosses indicate
    base VLMs and trained VLAs, respectively.
    Lines connect paired samples.
    Each point cloud is isotropically rescaled about its
    original centroid to a matched RMS radius for display.
    }
    \label{fig:visual-pca-depth-model}
\end{figure*}

\textbf{Task separability after adaptation.}
We next feed the same VQA samples into the fine-tuned VLA backbones and recompute task separability using the same procedure. Table~\ref{tab:task-separability-prepost} reports the pre- and post-adaptation scores, summarized by the normalized trapezoidal area under $S(d)$ over the four evaluated depths. Figure~\ref{fig:visual-pca-depth-model} provides complementary PCA visualizations before and after adaptation.

Language separability decreases for all five backbones, while visual separability decreases for four, with Qwen3-VL-4B as the exception. These reductions suggest that adaptation substantially reorganizes task- and capability-related representations, limiting the use of the same separability measure as a consistent indicator of capabilities before and after adaptation.

\section{Case Study}
\label{sec:case_study}

\begin{figure*}[t]
  \centering
  \includegraphics[width=\linewidth]{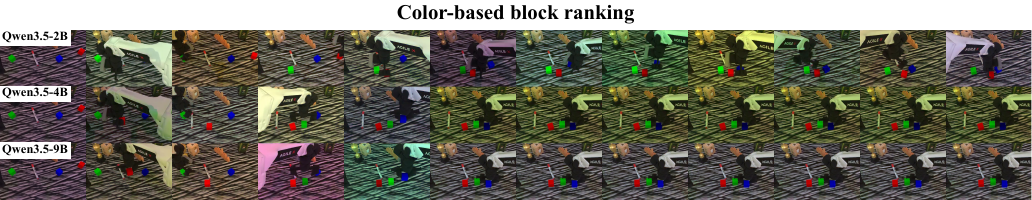}
  \caption{Color-based block ranking. Rows show Qwen3.5-2B (failure), 4B (success), and 9B (success), from top to bottom. The twelve frames in each row are ordered chronologically from left to right.}
  \label{fig:case_study_rgb}
\end{figure*}

\begin{figure*}[t]
  \centering
  \includegraphics[width=\linewidth]{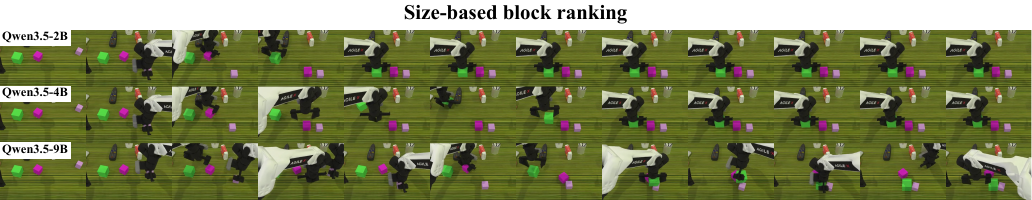}
  \caption{Size-based block ranking. Rows show Qwen3.5-2B (success), 4B (success), and 9B (failure), from top to bottom. The twelve frames in each row are ordered chronologically from left to right.}
  \label{fig:case_study_size}
\end{figure*}

To examine how differences in model scale and capability manifest in actions after VLA adaptation, we compare individual rollouts of policies built on Qwen3.5-2B, 4B, and 9B. Figures~\ref{fig:case_study_rgb} and~\ref{fig:case_study_size} show two block-ranking cases, each with twelve sampled frames per model.

\textbf{Task semantics and action execution.}
In the color-ranking case (Figure~\ref{fig:case_study_rgb}), the 2B policy moves the blocks but fails to establish the required color order, whereas the 4B and 9B policies succeed. The smaller model's behavior is consistent with difficulty following the task's semantic requirement, despite being able to manipulate the objects. The size-ranking case (Figure~\ref{fig:case_study_size}) illustrates a different failure: the 9B policy repeatedly picks up and repositions blocks without completing the arrangement within the recorded rollout, while the 2B and 4B policies succeed. Its repeated adjustments suggest difficulty with precise placement and stable execution.

These cases may indicate that larger backbones possess stronger task-related capabilities, while precise action execution remains a bottleneck. This suggests that scaling model capacity should be accompanied by more manipulation data and sufficient training of action generation, so that improved task understanding can translate into precise control. Insufficient adaptation may otherwise lead to repeated execution errors despite stronger task-related capabilities.

\section{Benchmark construction and examples}

Figure~\ref{fig:benchmark_construction_appendix} illustrates question construction for VLM-VLA-Bench. The benchmark contains 11,376 questions covering four visual input settings: single-view, multi-view, sequential, and multi-view sequential. Benchmark data and VLA checkpoints for five models will be released.

\subsection{Task-specific question construction}

We organize observations, instructions, and execution annotations from AgiBotWorld, DROID, RoboTwin 2.0, and ViFailback into manipulation-focused questions~\citep{agibotworld,droid,robotwin2,vifailback}. The following procedures define the visual evidence, answer, and distractors for each task.

\textbf{Relative Distance Perception (RDP).}
We mark scene objects with colored boxes and ask which object is closest to the camera or to a specified reference object. Camera-relative ordering uses estimated relative depth. For object-to-object comparisons, we back-project box centers using camera intrinsics and inverse relative disparity, then compare distances between the resulting pseudo-3D points. We discard ambiguous comparisons with insufficient separation between the nearest candidates and use the remaining objects as distractors.

\begin{table*}[t]
\centering
\caption{Overall sample rejection rates (\%). A dash indicates a task--input combination absent from the benchmark.}
\label{tab:benchmark-overall-rejection}
\footnotesize
\begin{tabular*}{\textwidth}{@{\extracolsep{\fill}}l*{10}{r}@{}}
\toprule
Input & RDP & RPL & CVM & VT & TCP & TD & NSP & LHP & PR & LER \\
\midrule
SV  & 81.89 & 79.54 & --    & --    & 89.73 & 82.49 & 73.88 & 86.74 & 87.88 & --    \\
MV  & 62.03 & 59.84 & 53.67 & 18.87 & 68.32 & 83.04 & --    & --    & 75.02 & --    \\
SQ  & --    & --    & --    & --    & --    & --    & 77.46 & 94.35 & 70.69 & 89.53 \\
MVS & 63.20 & 57.49 & 67.86 & 17.08 & --    & 86.53 & 72.88 & 75.88 & 62.02 & 4.63  \\
\bottomrule
\end{tabular*}
\end{table*}
\begin{table*}[t]
\centering
\caption{Manual rejection rates (\%). A dash indicates a task--input combination absent from the benchmark.}
\label{tab:benchmark-manual-rejection}
\footnotesize
\begin{tabular*}{\textwidth}{@{\extracolsep{\fill}}l*{10}{r}@{}}
\toprule
Input & RDP & RPL & CVM & VT & TCP & TD & NSP & LHP & PR & LER \\
\midrule
SV  & 58.44 & 53.04 & --    & --   & 70.72 & 82.49 & 69.82 & 72.26 & 78.99 & --   \\
MV  & 38.51 & 34.97 & 50.36 & 4.01 & 64.25 & 83.04 & --    & --    & 66.52 & --   \\
SQ  & --    & --    & --    & --   & --    & --    & 70.15 & 73.98 & 44.17 & 4.49 \\
MVS & 63.20 & 57.49 & 67.86 & 17.08 & --   & 86.53 & 72.88 & 75.88 & 62.02 & 4.63 \\
\bottomrule
\end{tabular*}
\end{table*}

\textbf{Relative Position Localization (RPL).}
We specify a target and a reference object using colored boxes and derive their directional relation from image-plane positions and relative depth. The question explicitly defines horizontal, vertical, and depth directions. Candidate answers include the correct single-axis or compound relation and alternative directions. We exclude cases near directional boundaries to reduce ambiguity in deciding which axes should appear in the answer.

\textbf{Cross-View Matching (CVM).}
We identify corresponding objects in synchronized camera views, designate a reference object in one view, and ask the model to find the same object in the other views. Colored boxes distinguish the reference and candidate objects. Distractors are other localized scene objects, and candidate colors and option order are arranged so that the answer cannot be determined merely by eliminating a camera view.

\textbf{Viewpoint Translation (VT).}
Given a reference view, we ask which candidate image shows the simultaneous observation from a specified target camera. The correct candidate is the synchronized target view; distractors come from other cameras or sufficiently separated moments. We shuffle the four image options. For MVS inputs, we provide three moments from two non-target cameras while keeping the target view among the candidates, preventing the additional observations from directly revealing the answer.

\textbf{Task-Centric Perception (TCP).}
We identify the object that the instruction requires the gripper to manipulate directly. Model-assisted object descriptions guide grounding and segmentation, producing colored target and distractor boxes. We check visibility, box size, overlap, and whether the target is the manipulated object rather than a destination or reference. Distractors must be distinct objects. Answer verification accepts or rejects the designated target rather than changing it to another box.

\textbf{Trajectory Decision (TD).}
We associate task instructions and annotated steps with recorded robot motions, using the relevant arm's trajectory as the correct candidate. Camera calibration projects trajectories onto observations, where colors and arrows indicate candidate identity and motion direction. Distractors primarily use other recorded motions from temporally separated steps or different episodes. We filter candidates that are too similar in endpoint or shape. MV questions distribute candidates across views; MVS questions retain trajectory annotations at the current moment and add historical observations.

\textbf{Next-Step Planning (NSP).}
We use step sequences and temporal boundaries to determine the behavior required after the current observation. Samples from the first quarter of a step target that step, while samples from the final quarter target the next step; intermediate positions are excluded. The correct answer is the corresponding step description, and distractors are distinct alternative steps from the same task. The final observation in SQ or MVS inputs defines the current state.

\textbf{Long-Horizon Planning (LHP).}
We ask the model to choose the sequence of steps needed to complete the task from the current state. Samples near a step's beginning include that step in the remaining sequence; those near its end begin with the next step. We require at least three remaining steps. The correct option preserves their annotated order, while distractors are constructed by reordering, omitting, or inserting steps. We then shuffle the answer options.

\textbf{Progress Recognition (PR).}
We ask how far the instructed step has progressed. The label is the current frame's normalized temporal position within the annotated step, expressed as an integer percentage. Three distractors differ from the label by at least 15 percentage points. To provide visual references, we include a matched step-start observation and examples of 0\%, 50\%, and 100\% progress from another episode. These references supplement the current observations under each input setting.

\textbf{Low-Level Error Recognition (LER).}
We extract observation sequences from normal and failed executions and ask which error is visible under the given instruction. Candidate categories are gripper 6D pose, task planning, gripper state, human intervention, and no observable failure. Labels follow the execution annotations, while subsequent checks assess whether the observed segment supports the assigned category. Questions restrict judgment to visible evidence, so an incomplete task sequence is not by itself treated as a failure.

\textbf{Multi-view sequential observations.}
We retrieve synchronized observations at three distinct moments from the source episodes and order them chronologically with a consistent camera order. Current annotations are retained, while earlier frames provide historical context. We preserve the question's target, options, and answer, and check current-frame alignment and temporal validity. VT and PR retain their task-specific candidate or reference images. TCP uses initial scenes without valid preceding observations and therefore does not include MVS questions.

\begin{figure*}[p]
\centering
\includegraphics[
    width=0.82\linewidth,
    height=0.80\textheight,
    keepaspectratio
]{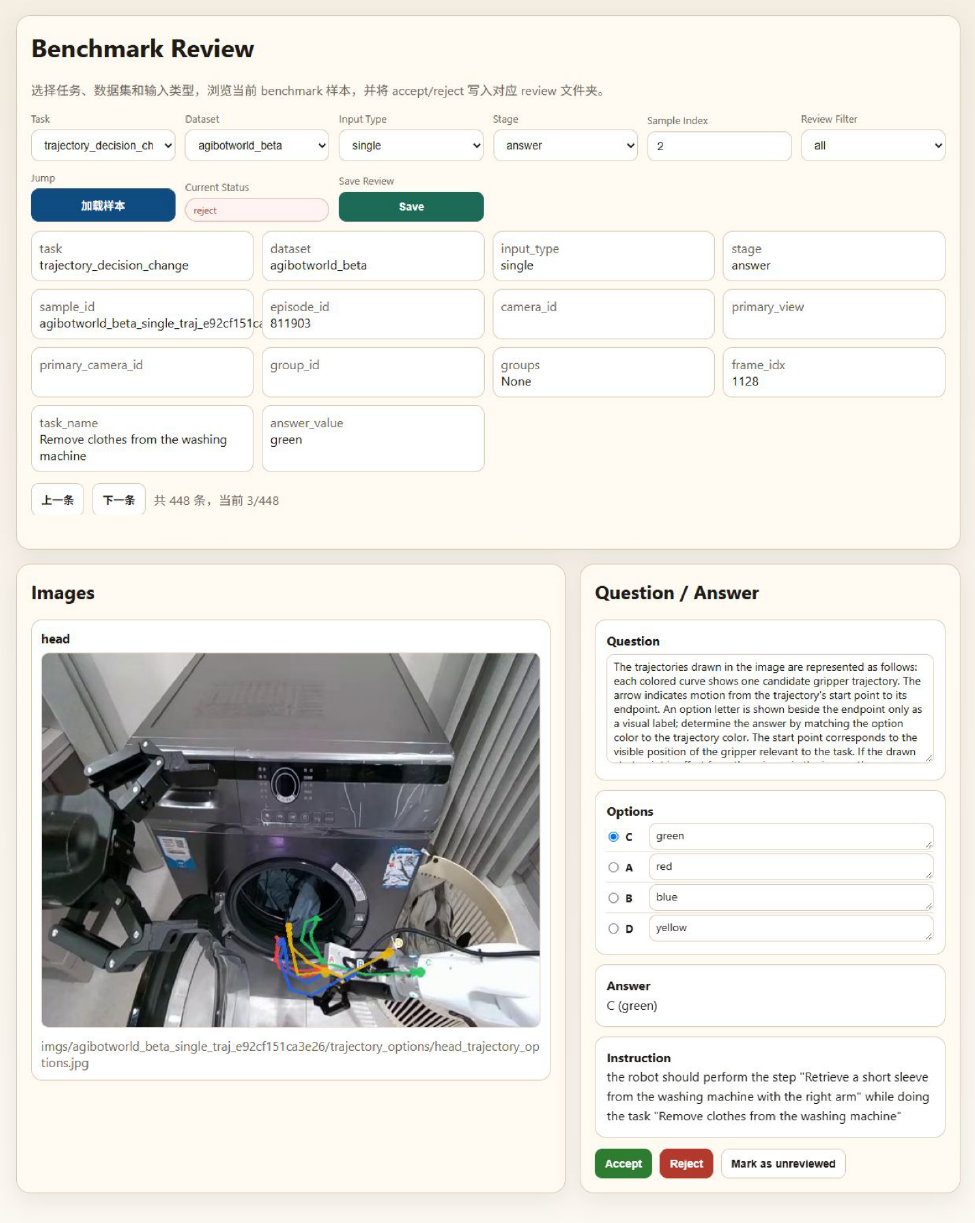}
\caption{Screenshot of the actual benchmark review interface.
Reviewers inspect observations, questions, options, and candidate
answers and record acceptance or rejection.
The local directory path is redacted.}
\label{fig:human-review-interface}
\end{figure*}

\begin{figure*}[t]
\centering
\includegraphics[width=\linewidth]{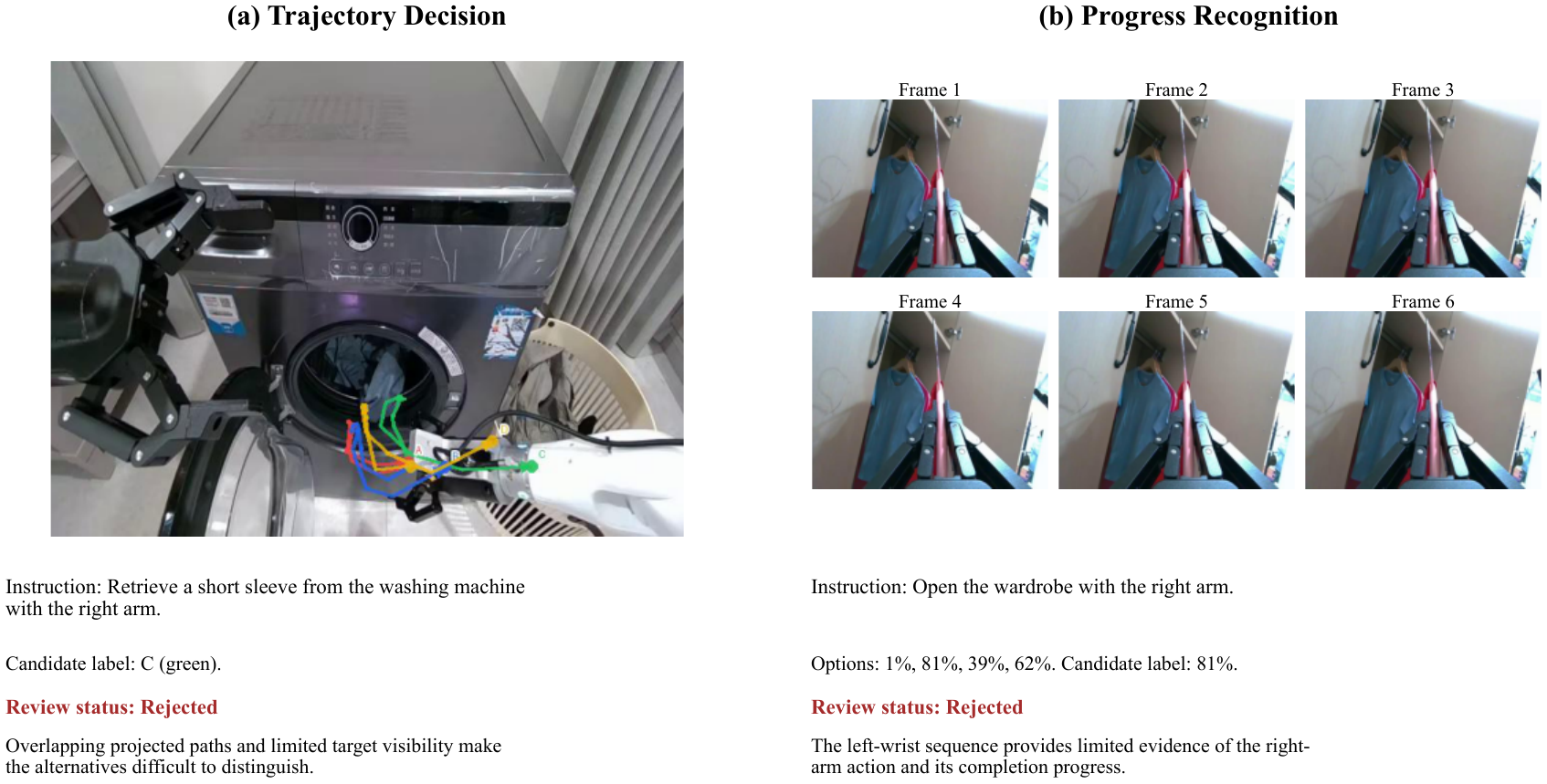}
\caption{Examples with recorded manual rejection decisions:
(a) trajectory decision and (b) progress recognition.
Images and candidate labels come from the rejected records.
The explanatory text summarizes visible issues identified during
inspection rather than reasons recorded in the original review logs.}
\label{fig:rejected-examples}
\end{figure*}

\subsection{Sample review}

\textbf{Three-stage quality control.}
First, observation screening removes low-quality images using sharpness, exposure, and contrast checks, while visual similarity and temporal spacing reduce near-duplicate observations. Second, task-specific validation checks object grounding, geometric ambiguity, answer consistency, distractor distinctness, and the sufficiency of temporal evidence, with model assistance where applicable. Third, manual review examines the images, question, options, and proposed answer together, followed by release checks on identifiers, answer-option consistency, image references, and image decoding.

\textbf{Rejection rates.}
Overall rejection rate measures the proportion of initial candidates not retained in the final benchmark. Manual-stage rejection rate measures the proportion of candidates remaining after preliminary screening that are not retained in the final benchmark.
Tables~\ref{tab:benchmark-overall-rejection} and~\ref{tab:benchmark-manual-rejection} report these rates by task and input type. A dash denotes a task--input combination absent from the benchmark.

\textbf{Review interface and rejected examples.}
Figure~\ref{fig:human-review-interface} shows the actual review interface, which presents observations alongside editable questions and options and records acceptance or rejection. Figure~\ref{fig:rejected-examples} shows two samples with recorded rejection decisions. Visual inspection illustrates the relevant quality concerns: overlapping projected trajectories can obscure the distinction between alternatives, while a wrist-camera sequence may provide insufficient evidence of the instructed action's progress.

\begin{table*}[p]
\centering
\caption{Task-level closed-loop success rates (\%) of multi-view VLA policies at 450k training steps on RoboTwin. Each task is evaluated on 100 episodes. Mean is the unweighted average over all 50 tasks.}
\label{tab:robotwin-success-mv}
\small
\setlength{\tabcolsep}{8pt}
\renewcommand{\arraystretch}{0.90}
\begin{tabular*}{\textwidth}{@{\extracolsep{\fill}}lrrrrr@{}}
\toprule
Task & SmolVLM2-2.2B & Qwen3-VL-4B & Qwen3.5-2B & Qwen3.5-4B & Qwen3.5-9B \\
\midrule
adjust\_bottle & 99.00 & 100.00 & 99.00 & 100.00 & 100.00 \\
beat\_block\_hammer & 76.00 & 77.00 & 79.00 & 84.00 & 88.00 \\
blocks\_ranking\_rgb & 71.00 & 84.00 & 97.00 & 93.00 & 91.00 \\
blocks\_ranking\_size & 58.00 & 63.00 & 72.00 & 58.00 & 66.00 \\
click\_alarmclock & 13.00 & 12.00 & 4.00 & 5.00 & 6.00 \\
click\_bell & 25.00 & 39.00 & 4.00 & 18.00 & 39.00 \\
dump\_bin\_bigbin & 95.00 & 95.00 & 97.00 & 94.00 & 89.00 \\
grab\_roller & 99.00 & 100.00 & 100.00 & 100.00 & 100.00 \\
handover\_block & 71.00 & 59.00 & 61.00 & 70.00 & 64.00 \\
handover\_mic & 83.00 & 85.00 & 97.00 & 91.00 & 92.00 \\
hanging\_mug & 35.00 & 15.00 & 30.00 & 52.00 & 35.00 \\
lift\_pot & 92.00 & 89.00 & 99.00 & 98.00 & 99.00 \\
move\_can\_pot & 66.00 & 57.00 & 61.00 & 61.00 & 73.00 \\
move\_pillbottle\_pad & 81.00 & 71.00 & 89.00 & 89.00 & 88.00 \\
move\_playingcard\_away & 95.00 & 94.00 & 95.00 & 99.00 & 98.00 \\
move\_stapler\_pad & 70.00 & 73.00 & 73.00 & 76.00 & 80.00 \\
open\_laptop & 100.00 & 100.00 & 100.00 & 100.00 & 100.00 \\
open\_microwave & 39.00 & 2.00 & 98.00 & 68.00 & 18.00 \\
pick\_diverse\_bottles & 67.00 & 37.00 & 71.00 & 62.00 & 74.00 \\
pick\_dual\_bottles & 83.00 & 47.00 & 79.00 & 69.00 & 88.00 \\
place\_a2b\_left & 70.00 & 85.00 & 83.00 & 86.00 & 86.00 \\
place\_a2b\_right & 71.00 & 82.00 & 79.00 & 82.00 & 85.00 \\
place\_bread\_basket & 74.00 & 78.00 & 78.00 & 80.00 & 82.00 \\
place\_bread\_skillet & 72.00 & 79.00 & 80.00 & 83.00 & 87.00 \\
place\_burger\_fries & 95.00 & 86.00 & 96.00 & 90.00 & 97.00 \\
place\_can\_basket & 57.00 & 48.00 & 56.00 & 57.00 & 66.00 \\
place\_cans\_plasticbox & 87.00 & 63.00 & 91.00 & 79.00 & 88.00 \\
place\_container\_plate & 98.00 & 96.00 & 98.00 & 97.00 & 98.00 \\
place\_dual\_shoes & 79.00 & 75.00 & 82.00 & 84.00 & 83.00 \\
place\_empty\_cup & 100.00 & 100.00 & 100.00 & 100.00 & 100.00 \\
place\_fan & 85.00 & 86.00 & 94.00 & 91.00 & 92.00 \\
place\_mouse\_pad & 68.00 & 77.00 & 71.00 & 72.00 & 72.00 \\
place\_object\_basket & 86.00 & 79.00 & 80.00 & 78.00 & 86.00 \\
place\_object\_scale & 79.00 & 81.00 & 84.00 & 88.00 & 87.00 \\
place\_object\_stand & 92.00 & 85.00 & 88.00 & 89.00 & 88.00 \\
place\_phone\_stand & 93.00 & 90.00 & 94.00 & 94.00 & 95.00 \\
place\_shoe & 96.00 & 96.00 & 99.00 & 96.00 & 98.00 \\
press\_stapler & 99.00 & 98.00 & 100.00 & 100.00 & 99.00 \\
put\_bottles\_dustbin & 41.00 & 18.00 & 76.00 & 55.00 & 73.00 \\
put\_object\_cabinet & 83.00 & 65.00 & 80.00 & 80.00 & 88.00 \\
rotate\_qrcode & 87.00 & 84.00 & 96.00 & 91.00 & 94.00 \\
scan\_object & 89.00 & 90.00 & 87.00 & 89.00 & 97.00 \\
shake\_bottle & 98.00 & 98.00 & 99.00 & 100.00 & 99.00 \\
shake\_bottle\_horizontally & 99.00 & 97.00 & 99.00 & 99.00 & 100.00 \\
stack\_blocks\_three & 45.00 & 44.00 & 63.00 & 40.00 & 52.00 \\
stack\_blocks\_two & 83.00 & 85.00 & 95.00 & 83.00 & 85.00 \\
stack\_bowls\_three & 55.00 & 43.00 & 69.00 & 65.00 & 76.00 \\
stack\_bowls\_two & 80.00 & 85.00 & 98.00 & 89.00 & 97.00 \\
stamp\_seal & 51.00 & 67.00 & 66.00 & 70.00 & 78.00 \\
turn\_switch & 74.00 & 77.00 & 71.00 & 76.00 & 81.00 \\
\midrule
\textbf{Mean} & 76.08 & 72.72 & 81.14 & 79.40 & 81.94 \\
\bottomrule
\end{tabular*}
\end{table*}

\begin{table*}[p]
\centering
\caption{Task-level closed-loop success rates (\%) of multi-view sequential VLA policies at 450k training steps on RoboTwin. Each task is evaluated on 100 episodes. Mean is the unweighted average over all 50 tasks.}
\label{tab:robotwin-success-mvs}
\small
\setlength{\tabcolsep}{8pt}
\renewcommand{\arraystretch}{0.90}
\begin{tabular*}{\textwidth}{@{\extracolsep{\fill}}lrrrrr@{}}
\toprule
Task & SmolVLM2-2.2B & Qwen3-VL-4B & Qwen3.5-2B & Qwen3.5-4B & Qwen3.5-9B \\
\midrule
adjust\_bottle & 100.00 & 98.00 & 100.00 & 100.00 & 100.00 \\
beat\_block\_hammer & 89.00 & 83.00 & 89.00 & 90.00 & 92.00 \\
blocks\_ranking\_rgb & 89.00 & 87.00 & 85.00 & 92.00 & 96.00 \\
blocks\_ranking\_size & 70.00 & 63.00 & 54.00 & 71.00 & 68.00 \\
click\_alarmclock & 100.00 & 100.00 & 100.00 & 100.00 & 100.00 \\
click\_bell & 100.00 & 100.00 & 100.00 & 100.00 & 100.00 \\
dump\_bin\_bigbin & 95.00 & 97.00 & 98.00 & 96.00 & 94.00 \\
grab\_roller & 100.00 & 100.00 & 100.00 & 100.00 & 100.00 \\
handover\_block & 76.00 & 56.00 & 78.00 & 87.00 & 83.00 \\
handover\_mic & 91.00 & 80.00 & 92.00 & 94.00 & 95.00 \\
hanging\_mug & 40.00 & 48.00 & 42.00 & 43.00 & 66.00 \\
lift\_pot & 90.00 & 78.00 & 75.00 & 96.00 & 95.00 \\
move\_can\_pot & 74.00 & 54.00 & 68.00 & 75.00 & 83.00 \\
move\_pillbottle\_pad & 85.00 & 83.00 & 85.00 & 91.00 & 96.00 \\
move\_playingcard\_away & 100.00 & 100.00 & 98.00 & 99.00 & 99.00 \\
move\_stapler\_pad & 71.00 & 76.00 & 72.00 & 83.00 & 87.00 \\
open\_laptop & 99.00 & 99.00 & 99.00 & 100.00 & 100.00 \\
open\_microwave & 48.00 & 2.00 & 49.00 & 31.00 & 39.00 \\
pick\_diverse\_bottles & 58.00 & 42.00 & 60.00 & 77.00 & 80.00 \\
pick\_dual\_bottles & 75.00 & 51.00 & 62.00 & 86.00 & 91.00 \\
place\_a2b\_left & 65.00 & 85.00 & 80.00 & 89.00 & 89.00 \\
place\_a2b\_right & 73.00 & 76.00 & 83.00 & 91.00 & 86.00 \\
place\_bread\_basket & 77.00 & 75.00 & 80.00 & 88.00 & 81.00 \\
place\_bread\_skillet & 77.00 & 78.00 & 79.00 & 85.00 & 87.00 \\
place\_burger\_fries & 91.00 & 92.00 & 91.00 & 94.00 & 95.00 \\
place\_can\_basket & 67.00 & 66.00 & 53.00 & 76.00 & 70.00 \\
place\_cans\_plasticbox & 92.00 & 78.00 & 90.00 & 95.00 & 98.00 \\
place\_container\_plate & 99.00 & 97.00 & 96.00 & 99.00 & 98.00 \\
place\_dual\_shoes & 83.00 & 83.00 & 86.00 & 88.00 & 88.00 \\
place\_empty\_cup & 98.00 & 100.00 & 99.00 & 100.00 & 100.00 \\
place\_fan & 89.00 & 81.00 & 90.00 & 91.00 & 93.00 \\
place\_mouse\_pad & 81.00 & 76.00 & 76.00 & 82.00 & 85.00 \\
place\_object\_basket & 79.00 & 77.00 & 76.00 & 92.00 & 78.00 \\
place\_object\_scale & 78.00 & 84.00 & 82.00 & 94.00 & 87.00 \\
place\_object\_stand & 90.00 & 94.00 & 89.00 & 93.00 & 90.00 \\
place\_phone\_stand & 95.00 & 97.00 & 95.00 & 97.00 & 99.00 \\
place\_shoe & 96.00 & 98.00 & 99.00 & 99.00 & 99.00 \\
press\_stapler & 99.00 & 100.00 & 99.00 & 98.00 & 100.00 \\
put\_bottles\_dustbin & 42.00 & 11.00 & 60.00 & 82.00 & 74.00 \\
put\_object\_cabinet & 74.00 & 68.00 & 79.00 & 94.00 & 86.00 \\
rotate\_qrcode & 94.00 & 92.00 & 97.00 & 90.00 & 94.00 \\
scan\_object & 85.00 & 81.00 & 93.00 & 92.00 & 97.00 \\
shake\_bottle & 100.00 & 99.00 & 100.00 & 100.00 & 100.00 \\
shake\_bottle\_horizontally & 99.00 & 100.00 & 99.00 & 100.00 & 100.00 \\
stack\_blocks\_three & 58.00 & 44.00 & 71.00 & 77.00 & 85.00 \\
stack\_blocks\_two & 96.00 & 84.00 & 92.00 & 97.00 & 98.00 \\
stack\_bowls\_three & 68.00 & 41.00 & 70.00 & 73.00 & 78.00 \\
stack\_bowls\_two & 89.00 & 82.00 & 91.00 & 96.00 & 98.00 \\
stamp\_seal & 70.00 & 69.00 & 61.00 & 80.00 & 83.00 \\
turn\_switch & 68.00 & 82.00 & 71.00 & 76.00 & 69.00 \\
\midrule
\textbf{Mean} & 82.44 & 77.74 & 82.66 & 88.38 & 88.98 \\
\bottomrule
\end{tabular*}
\end{table*}

\subsection{Benchmark examples}

This section presents representative examples from the ten tasks
in VLM-VLA-Bench, illustrating the manipulation-related
capabilities and visual input types covered by the benchmark.

\begin{figure*}[tp]
    \centering
    \includegraphics[width=\textwidth]
    {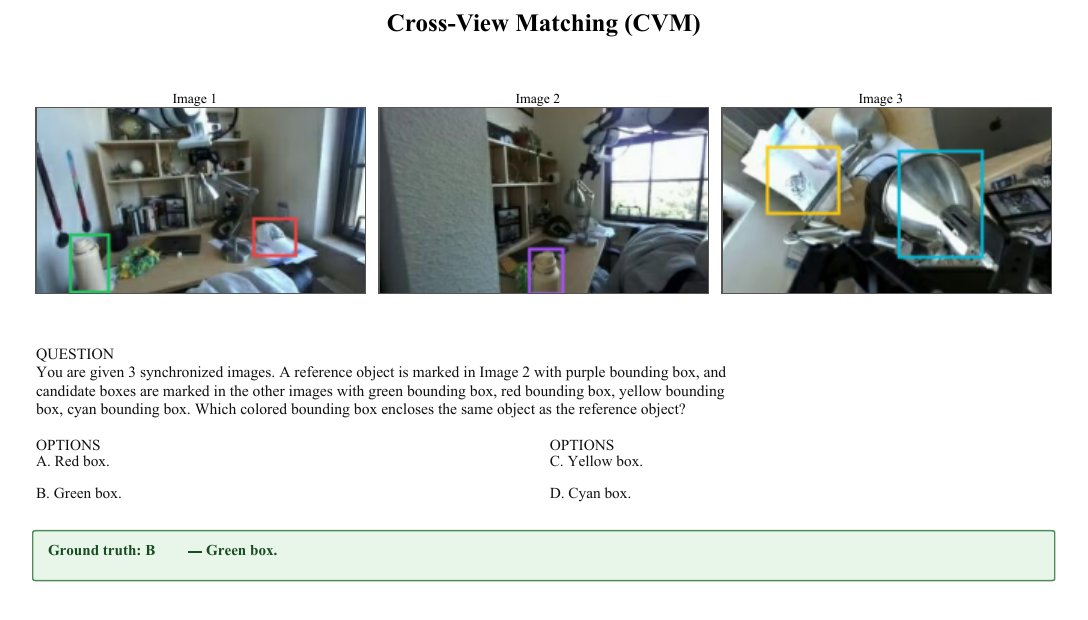}
\end{figure*}

\begin{figure*}[tp]
    \centering
    \includegraphics[width=\textwidth]
    {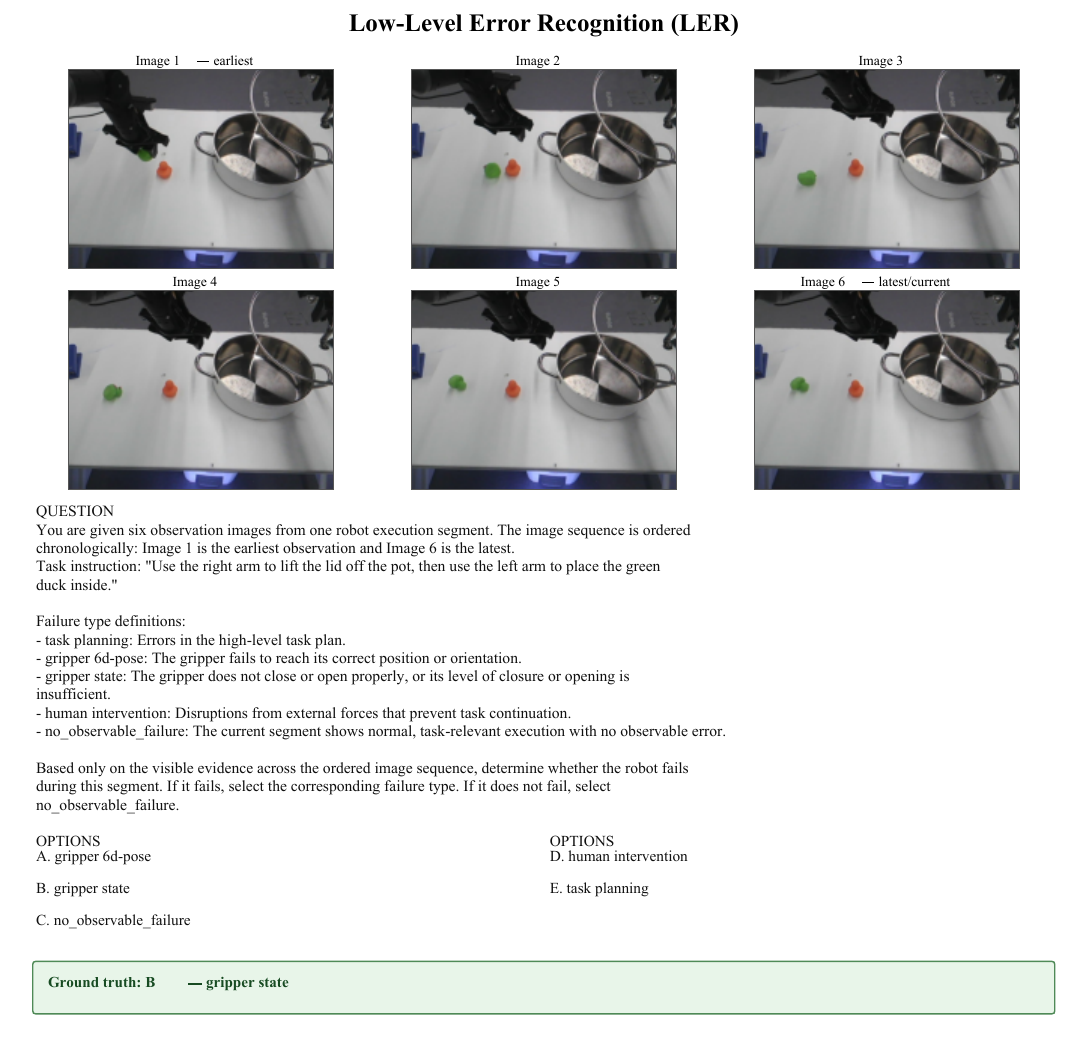}
\end{figure*}

\begin{figure*}[tp]
    \centering
    \includegraphics[width=\textwidth]
    {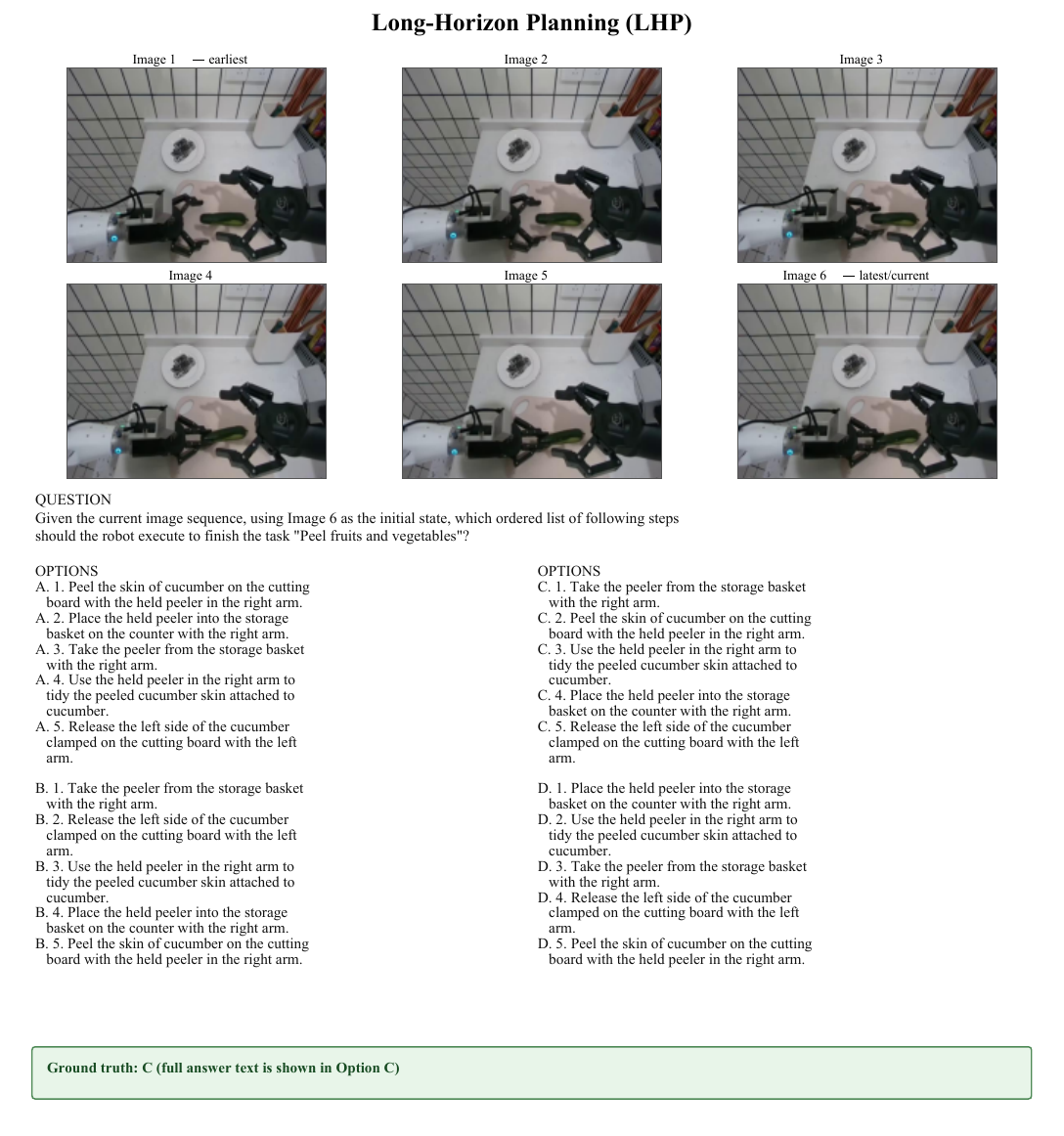}
\end{figure*}

\begin{figure*}[tp]
    \centering
    \includegraphics[width=\textwidth]
    {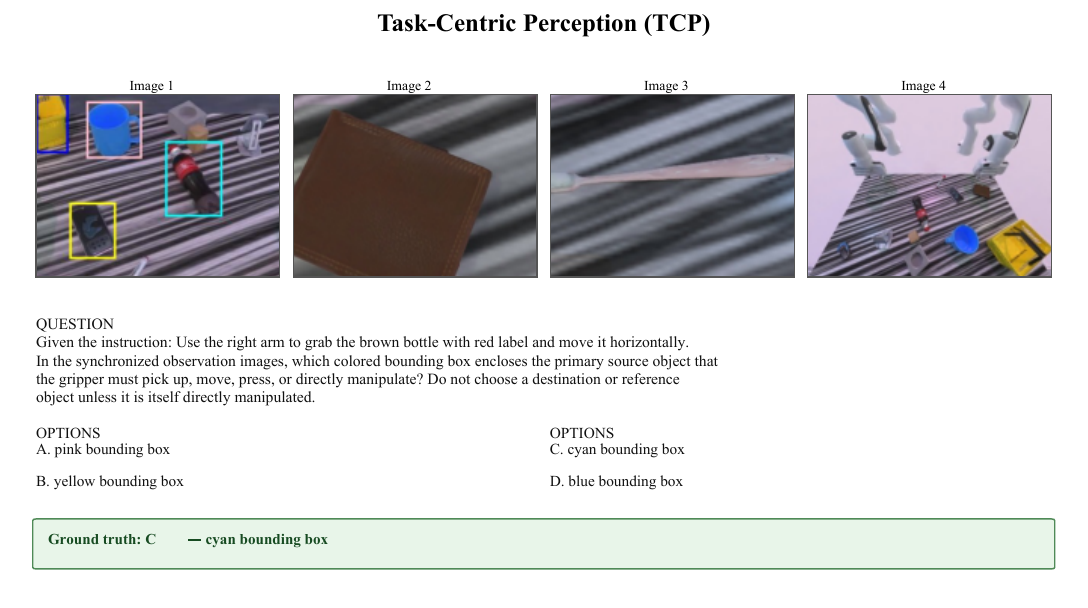}
\end{figure*}

\begin{figure*}[tp]
    \centering
    \includegraphics[width=\textwidth]
    {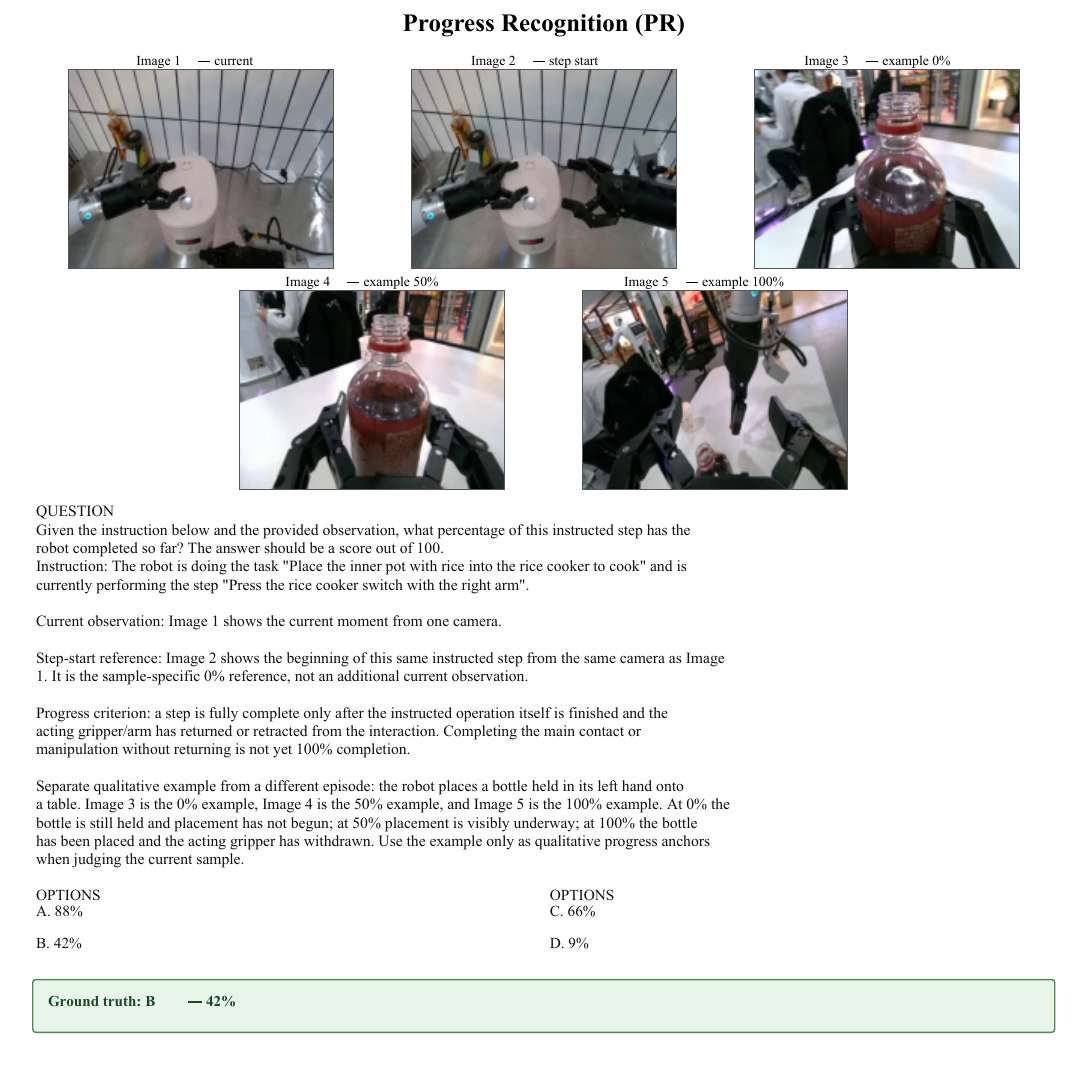}
\end{figure*}

\begin{figure*}[tp]
    \centering
    \includegraphics[width=\textwidth]
    {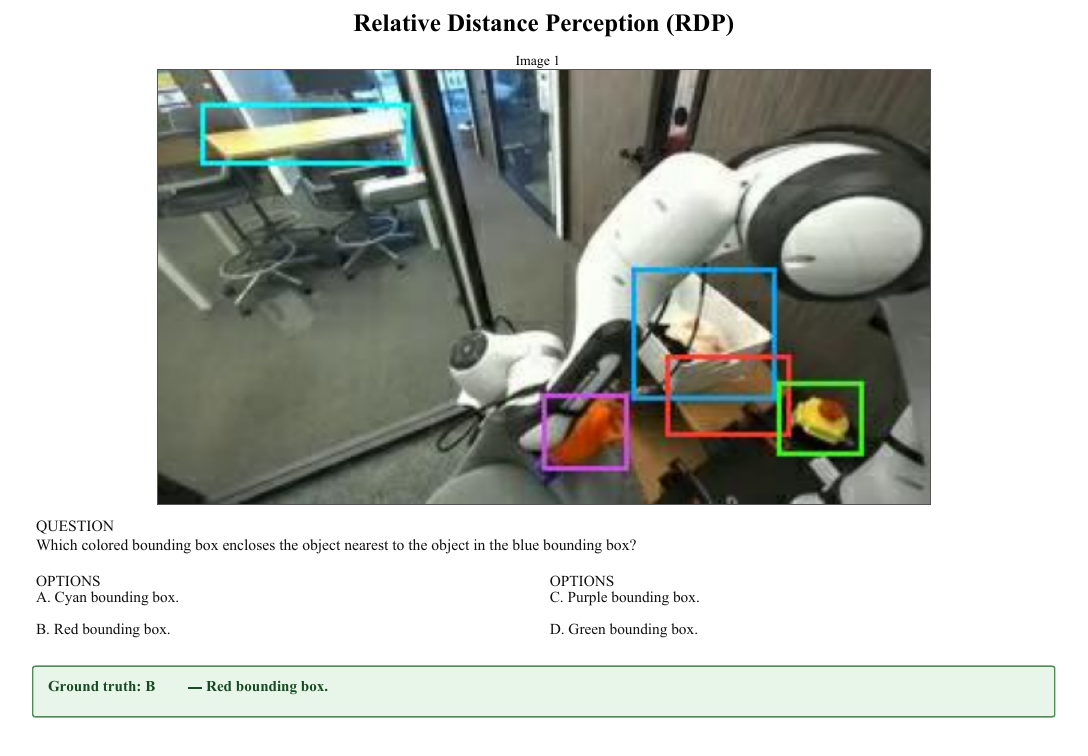}
\end{figure*}

\begin{figure*}[tp]
    \centering
    \includegraphics[width=\textwidth]
    {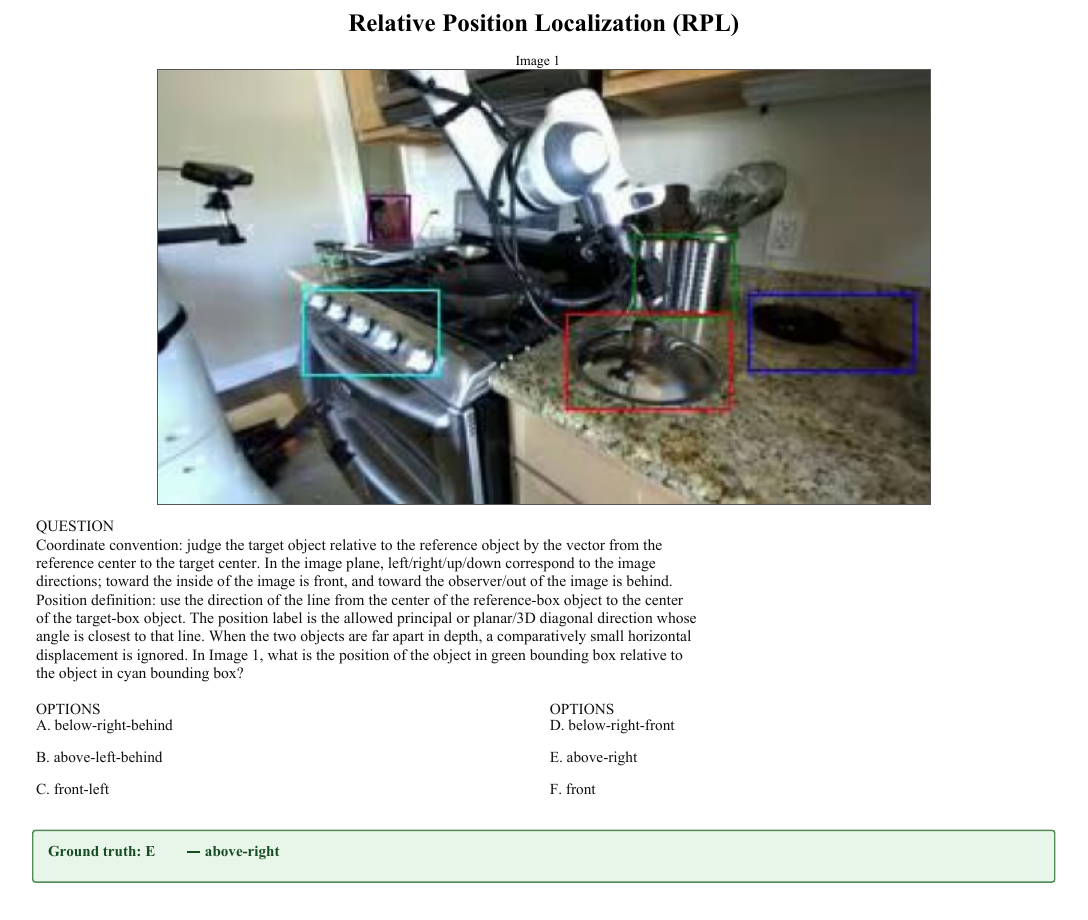}
\end{figure*}

\begin{figure*}[tp]
    \centering
    \includegraphics[width=\textwidth]
    {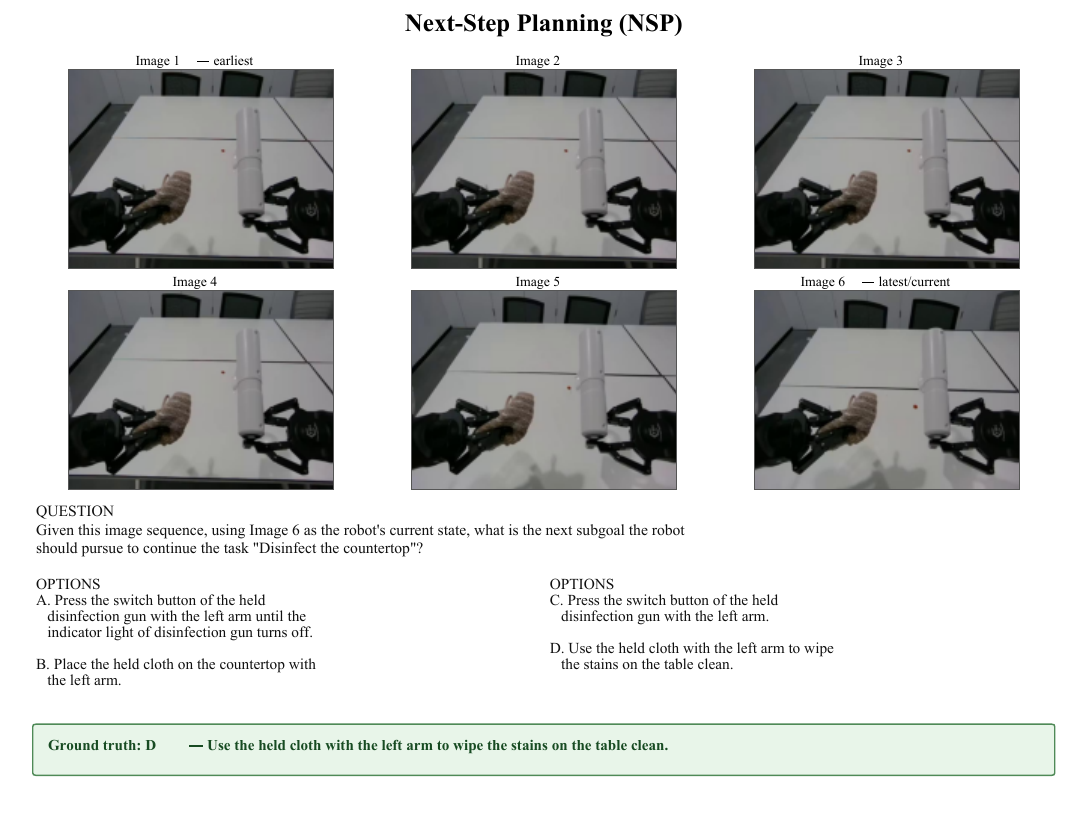}
\end{figure*}

\begin{figure*}[tp]
    \centering
    \includegraphics[width=\textwidth]
    {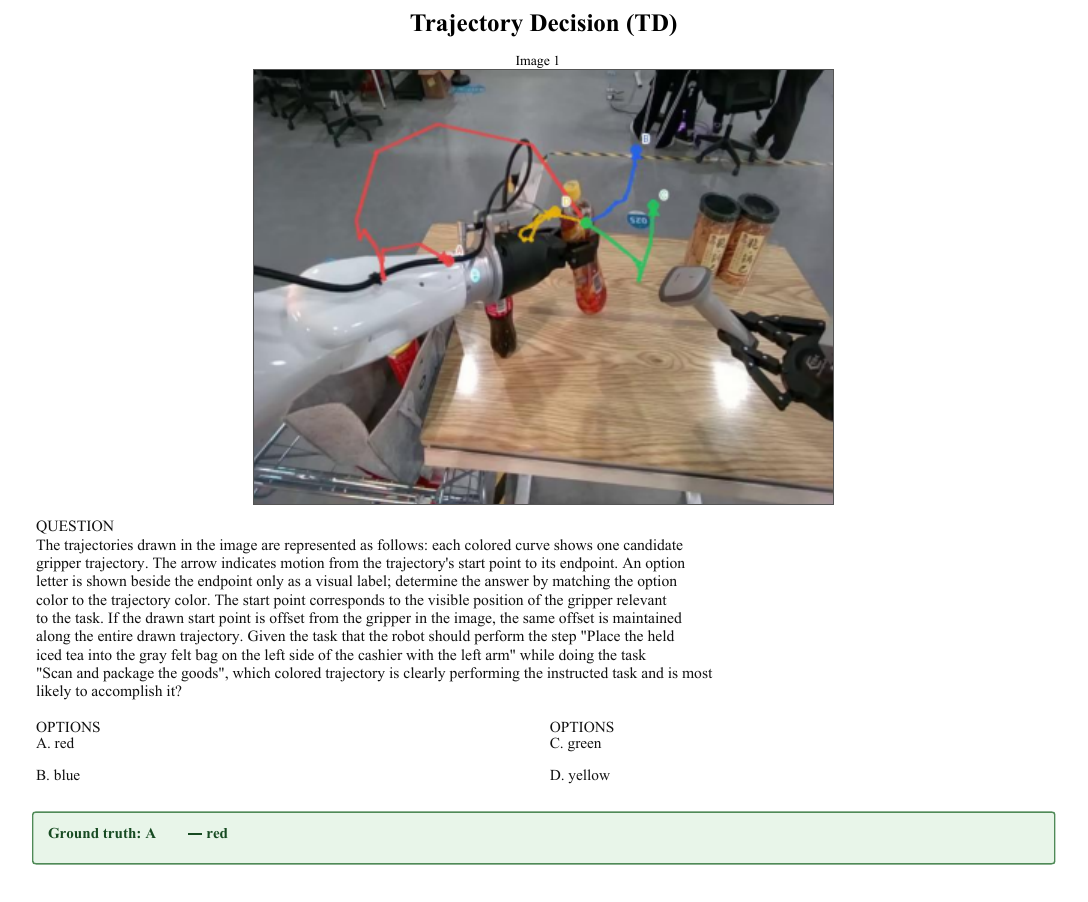}
\end{figure*}

\begin{figure*}[tp]
    \centering
    \includegraphics[width=\textwidth]
    {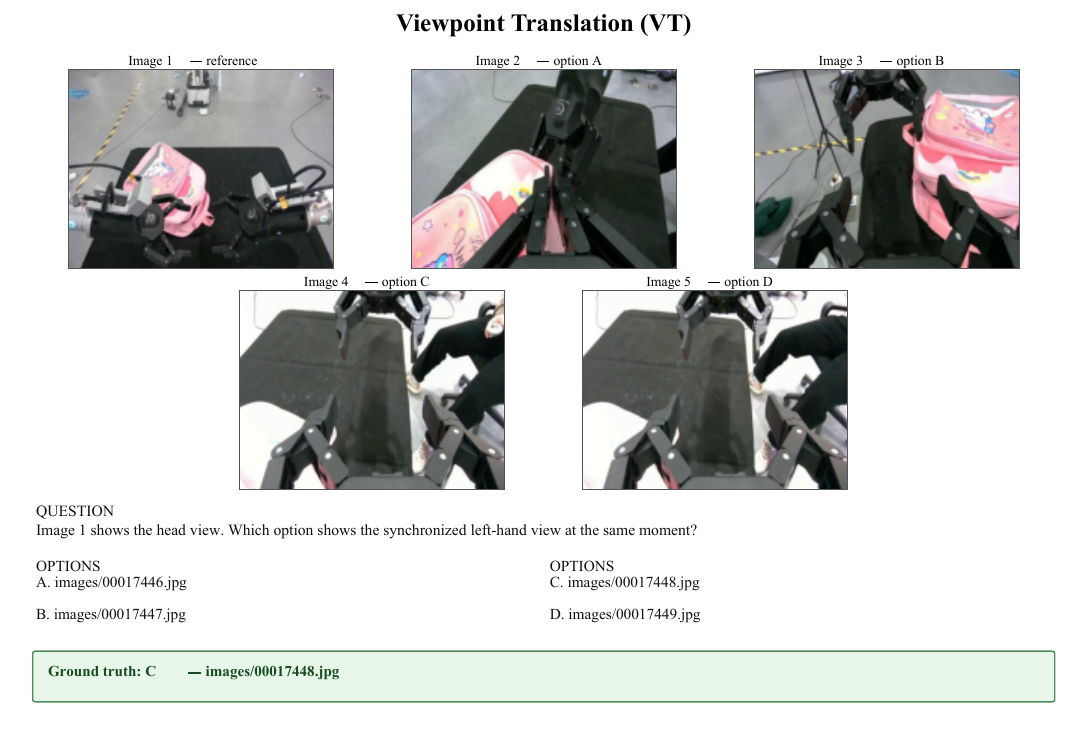}
\end{figure*}

%
% \clearpage
% {\small
% \bibliographystyle{ieeenat_fullname}
% \bibliography{supplement_refs}
% }

\end{document}